%% file: iclr2027_conference.tex
\documentclass{article} 
\usepackage{iclr2027_conference,times}

\input{math_commands.tex}

\usepackage{hyperref}
\usepackage{url}

\usepackage{amsmath,amssymb,amsfonts,amsthm,mathtools}
\usepackage{graphicx}
\usepackage{booktabs}
\usepackage[capitalize,noabbrev]{cleveref}
\usepackage{multirow}
\usepackage{array}
\usepackage{algorithm}
\usepackage{algorithmic}
\usepackage{xcolor}
\usepackage[font=small,skip=0pt]{caption}
\usepackage{tikz}
\usetikzlibrary{arrows.meta}
\title{TangentMol: Local Tangent Consistency for Few-Step 3D Molecular Generation}

\author{Peining Zhang$^{1}$ \qquad Minghu Song$^{2}$ \qquad Jinbo Bi$^{1}$\\
\normalfont\small $^{1}$University of Connecticut, USA\\
\normalfont\small $^{2}$Institute of Health and Medicine, Hefei Comprehensive National Science Center, China\\
\normalfont\small\texttt{peining.zhang@uconn.edu}\quad\texttt{minghu.song@ihm.ac.cn}\quad\texttt{jinbo.bi@uconn.edu}}
\hypersetup{hidelinks,pdfauthor={Peining Zhang, Minghu Song, Jinbo Bi},
pdftitle={TangentMol: Local Tangent Consistency for Few-Step 3D Molecular Generation}}
\iclrfinalcopy
\begin{document}

\maketitle

\begin{abstract}
Diffusion and flow-based models generate 3D molecules by gradually denoising random initial structures over many steps, jointly refining atomic coordinates and chemical structure (atom types, bonds, and charges).
Reducing the number of steps lowers sampling cost, but each step must then make a large update, and sample quality degrades when the model's predictions change sharply across noise levels.
Consistency training mitigates this for continuous data by encouraging agreement between predictions at nearby noise levels, but it does not naturally extend to chemical structure, which changes through discrete jumps rather than along a continuous path.
In this study, we introduce TangentMol, a teacher-free training objective that keeps predictions of both coordinates and chemical structure consistent across nearby noise levels.
From the noisy molecule already used in standard training, a single Jacobian--vector product computes how each prediction changes along a shared coordinate--time direction.
We use the coordinate tangent to form a regression target and the categorical tangents to form soft probability targets for atom, bond, and charge predictions.
These terms are added to the standard denoising loss and leave the network architecture and sampler unchanged.
Compared with the same-configuration VEDA-FS baseline, TangentMol reduces Fr\'{e}chet ChemNet Distance from 4.15 to 0.99 on QM9 (8 steps) and from 28.60 to 13.50 on GEOM-Drugs (16 steps), while raising 4-step QM9 connected validity from 53.3\% to 79.3\%.
At 8 steps on GEOM-Drugs, TangentMol surpasses 16-step VEDA, FlowMol2, and FlowMol3 in connected validity, molecule stability, FCD, and strain energy.
In pocket-conditioned generation on CrossDocked, it raises 3D validity from 45.3\% to 62.8\% at 10 steps over PocketVE.
Code is available at \url{https://github.com/peiningzhang/TangentMol}.
\end{abstract}

\input{sections/1_introduction}
\input{sections/2_related_work}
\input{sections/3_background}
\input{sections/4_method}
\input{sections/5_experiments}
\input{sections/6_conclusion}

\newpage
\subsection*{AI use statement}
We used generative AI tools primarily for manuscript drafting and editing, literature search and summarization, and occasional discussion of research ideas and experimental presentation. Generative AI was also used on a limited basis to assist with code review and debugging.
Generative AI was also used to assist in deriving and checking the mathematical derivations in the appendix, including the tangent-offset and categorical semi-gradient analyses (\cref{app:offset-interpretation,app:categorical-geometry}). The authors verified every step of these derivations.
The core methodology, implementation decisions, experimental configurations, and interpretation of the reported results were developed and determined by the authors. AI-assisted code suggestions were reviewed before use, and all reported numerical results were obtained from experiments conducted by the authors. References and technical claims suggested through generative AI were checked against the original sources.
We did not use generative AI to generate training or evaluation datasets, fabricate or modify experimental measurements, or autonomously determine the conclusions of this work. We have reviewed all AI-assisted content and take responsibility for the final manuscript and results.



\subsection*{Reproducibility Statement}
We provide methodological and experimental details for reproducing TangentMol throughout the paper and appendix.
Section~\ref{sec:method} specifies the objective and same-state JVP target construction. Appendices~\ref{app:training-hyperparameters}--\ref{app:algorithm} report dataset-specific training and sampling settings, masking and loss reductions, and the training algorithm, while Appendix~\ref{app:offset-interpretation} gives the tangent derivations.
Section~\ref{sec:setup} reports the evaluation protocols and training-time overhead, and Appendices~\ref{app:qm9-geom-tables} and~\ref{app:crossdocked-results} provide the complete numerical operating points.
An anonymized code repository is available at \url{https://anonymous.4open.science/r/TangentMol-5CA3/}, with training, sampling, and evaluation code and configuration scripts for the unconditional QM9 and GEOM-Drugs experiments.



\bibliography{iclr2027_conference}
\bibliographystyle{iclr2027_conference}
\newpage
\appendix
\setcounter{table}{0}
\setcounter{figure}{0}
\renewcommand{\thetable}{A\arabic{table}}
\renewcommand{\thefigure}{A\arabic{figure}}
\renewcommand{\theHtable}{A\arabic{table}}
\renewcommand{\theHfigure}{A\arabic{figure}}
\input{sections/A_appendix}

\end{document}

%% file: math_commands.tex
\usepackage{amsmath,amsfonts,bm}

\def\eqref#1{equation~\ref{#1}}

\def\1{\bm{1}}

\newcommand{\valid}{\mathcal{D_{\mathrm{valid}}}}

\def\va{{\bm{a}}}
\def\vb{{\bm{b}}}

\def\vq{{\bm{q}}}

\def\vx{{\bm{x}}}

\def\vz{{\bm{z}}}

\DeclareMathAlphabet{\mathsfit}{\encodingdefault}{\sfdefault}{m}{sl}
\SetMathAlphabet{\mathsfit}{bold}{\encodingdefault}{\sfdefault}{bx}{n}

\def\gM{{\mathcal{M}}}

\def\gP{{\mathcal{P}}}

\newcommand{\R}{\mathbb{R}}

\newcommand{\softmax}{\mathrm{softmax}}

\newcommand{\KL}{D_{\mathrm{KL}}}

\DeclareMathOperator*{\argmax}{arg\,max}

\newcommand{\dashcell}{\multicolumn{1}{c}{--}}

%% file: sections/1_introduction.tex
\section{Introduction}
\label{sec:introduction}

Three-dimensional molecular generation jointly models chemical structure and spatial arrangement, producing candidates for virtual screening, property optimization, and structure-based drug design.
High-quality samples must be chemically valid, geometrically plausible, and representative of the data distribution. 
These criteria are distinct: a valid molecular graph can have a strained conformation, while valid molecules with plausible geometries may still fail to capture the diversity of the data.
Large-scale applications such as virtual screening must also meet these requirements at low sampling cost.

Equivariant diffusion and flow-matching models, which generate molecules by iteratively refining random noise over a sequence of sampling steps, have shown strong performance in jointly generating 3D atomic coordinates and discrete molecular structure~\citep{hoogeboom2022equivariant,irwin2025semlaflow,zhang2026veda}.
However, allocating more sampling steps increases computational cost, making generation quality at small sampling budgets particularly important for high-throughput applications.
With only a few sampling steps, each prediction of the clean molecule drives a large update to both continuous coordinates and discrete atom, bond, and charge variables.
Errors across these outputs can therefore interact: an incorrect bond prediction can conflict with the predicted geometry, while an otherwise valid graph can acquire an implausible conformation.
To make these large updates more reliable, we supervise how predictions respond to a shared change in molecular state and noise level.

In continuous domains, consistency models enable few-step sampling by training predictions at different noise levels along the same sampling trajectory to agree~\citep{song2023consistency,lu2025simplifying}, while distillation provides another route~\citep{yin2024one}.
In molecular generation, teacher-based distillation approaches such as FlashMol~\citep{wei2026flashmol} demonstrate competitive few-step generation, but require a pretrained teacher and an additional multi-stage training pipeline.
We instead pursue a single-stage, teacher-free objective for few-step molecular generation.

A central challenge for consistency training is the mismatch in output geometry: coordinates are Euclidean, whereas categorical predictive distributions lie on probability simplices.
Moreover, the deterministic probability-flow trajectory used in standard continuous consistency training is not directly available for categorical diffusion, in which atom, bond, and charge types change through random discrete jumps~\citep{sahoo2025diffusion}.
A local tangent objective offers a way forward: at a single noisy state, it can probe a shared coordinate--time direction with the categorical state held fixed, while supervising coordinate and categorical predictions in their respective output spaces.

To address these challenges, we introduce \textbf{TangentMol}, which extends the local tangent view of continuous-time consistency training~\citep{lu2025simplifying} to the joint coordinate and categorical outputs of 3D molecular generators.
From the noisy state already sampled for denoising training, an ordinary forward pass predicts coordinates and categorical logits, while a single Jacobian--vector product (JVP) measures their tangents, that is, how both outputs change along the sampled coordinate--time direction.
The coordinate tangent yields a directional regression target and the categorical tangents yield soft probability targets for atom, bond, and charge predictions, matched with KL divergence. Both terms are added to the standard denoising loss.

Our contributions are as follows:
\begin{enumerate}
    \item \textbf{Single-state tangent objective.} TangentMol is a teacher-free consistency objective that supervises coordinate and categorical predictions with one joint JVP at the noisy state already used for denoising, requiring no second noisy state or changes to inference.
    \item \textbf{Modality-specific targets.} We construct a directional regression target for coordinates and probability targets from corrected logits for categorical predictions, and derive local semi-gradients that show how the two updates differ.
    \item \textbf{Few-step gains with controlled attribution.} TangentMol improves few-step generation on QM9, GEOM-Drugs, and pocket-conditioned CrossDocked, while controlled ablations separate gains from the few-step training configuration from those associated with the tangent objectives. An additional QM9 study with FlowMol3 tests transfer to a different backbone and flow-matching path.
\end{enumerate}

%% file: sections/2_related_work.tex
\section{Related Work}
\label{sec:related}

\paragraph{Mixed continuous--categorical molecular generation.}
Early diffusion models showed that molecular coordinates and atom identities can be denoised jointly with an equivariant network~\citep{hoogeboom2022equivariant}.
MiDi added bonds and generated the molecular graph together with its 3D coordinates~\citep{vignac2023midi}, and GeoLDM moved diffusion into a learned latent space~\citep{xu2023geometric}.
EQGAT-diff compared design choices for such joint diffusion models~\citep{le2024navigating}.
SemlaFlow introduced an efficient equivariant flow-matching architecture with coordinate and categorical outputs~\citep{irwin2025semlaflow}. FlowMol2 (FlowMol-CTMC) studies discrete flow matching for joint molecular generation~\citep{dunn2024discrete}, and FlowMol3 used self-conditioning, fake atoms, and train-time geometry distortion to address inference-time distribution drift~\citep{dunn2026flowmol3}.
VEDA combined variance-exploding (VE) diffusion over coordinates with masked discrete diffusion over chemical categories~\citep{zhang2026veda}, and we adopt it as the base model for our unconditional experiments.
Pocket-conditioned generators must also keep ligands chemically valid and compatible with the protein pocket~\citep{guan2023d,peng2022pocket2mol,schneuing2024structure}.
TAGMol added target-aware guidance to a mixed equivariant generator~\citep{dorna2024tagmol}.
EvoEGF-Mol coupled geometry and chemical attributes through exponential-family flows for structure-based drug design~\citep{jin2026evoegfmol}.
PocketVE applies VE diffusion to structure-based generation with an emphasis on stability and property guidance~\citep{zhang2026pocketve} and serves as the base model for our pocket-conditioned experiments.

\paragraph{Few-step consistency.}
Consistency Models enforce agreement between predictions at different points of a diffusion trajectory, enabling generation with fewer network evaluations~\citep{song2023consistency}.
Continuous-time formulations such as sCM study the local tangent limit using Jacobian--vector-product (JVP) supervision~\citep{lu2025simplifying}, while MeanFlow learns interval-average velocities through a related total-derivative identity~\citep{geng2026mean}.
Other approaches learn finite jumps explicitly, as in Shortcut Models~\citep{frans2025one}, or distill a pretrained diffusion teacher, as in DMD~\citep{yin2024one}.
These ideas have been applied to molecular scaffold hopping, conformation generation, and context-to-molecule generation~\citep{yoo2024turbohopp,fan2024ec,huang2026rmflow}, and FlashMol further adapts DMD to few-step 3D molecular generation~\citep{wei2026flashmol}.
TangentMol instead uses single-state local tangent supervision without solver rollouts, explicit jump-size conditioning, or a pretrained teacher.

\paragraph{Categorical diffusion and consistency.}
Discrete diffusion models categorical variables through transitions on finite state spaces, including structured, multinomial, and continuous-time formulations~\citep{austin2021structured,hoogeboom2021argmax,campbell2022continuous,campbell2024generative}.
In molecular generation, such categorical dynamics are typically coupled to a separate coordinate process~\citep{vignac2023midi}.
The Diffusion Duality clarifies that the deterministic probability-flow trajectory used by standard continuous consistency methods is not available in the same form for masked categorical diffusion~\citep{sahoo2025diffusion}.
Recent discrete consistency methods instead use alternative constructions: Consistent Diffusion Language Models supervise distributions over exact posterior bridges~\citep{amin2026consistent}, while concurrent DBTM learns time-independent discrete transport maps with JVP-based corrections~\citep{tang2026discrete}.
TangentMol retains a time-conditioned molecular denoiser and uses the same local input direction to construct coordinate regression and categorical probability targets.
We adapt dParallel's certainty regularizer as an auxiliary term~\citep{chen2026dparallel}. The logit sCT objective constructs categorical targets from the shared coordinate--time tangent.

%% file: sections/3_background.tex
\section{Background and Problem Setup}
\label{sec:background}

\subsection{Mixed molecular state}
\label{sec:hybrid-state}

We represent a molecule with $N$ atoms as
\begin{equation}
    \gM = (\vx,\vz),
    \qquad \vz=(\va,\vb,\vq),
    \qquad
    \vx\in\R^{N\times 3},
\end{equation}
where $\vx$ contains atomic coordinates and $\vz$ collects atom-type, pairwise-bond, and charge categories.
For target-aware generation, the model additionally conditions on a fixed protein-pocket representation $\gP$, and omitting $\gP$ gives unconditional generation.

The molecular generator $F_\theta$ is $\mathrm{E}(3)$-equivariant on coordinate outputs and $\mathrm{E}(3)$-invariant on categorical logits, meaning that applying the same rotation or translation to the input molecule (and to the pocket $\gP$, when present) transforms the predicted coordinates accordingly and leaves the categorical logits unchanged:
\begin{equation}
    (D^x_\theta,Z^z_\theta)
    =
    F_\theta(\gM_t,t,\gP),
    \label{eq:network}
\end{equation}
where, given the noisy molecule $\gM_t$ at noise level $t$ (\cref{sec:corruption}), $D^x_\theta$ predicts clean coordinates and $Z^z_\theta$ collects the categorical logits, with $p^z_\theta=\softmax(Z^z_\theta)$ applied blockwise.
This interface follows the mixed equivariant generators used by SemlaFlow and TAGMol~\citep{irwin2025semlaflow,dorna2024tagmol}.

\subsection{Continuous and categorical corruption}
\label{sec:corruption}

Coordinates follow the variance-exploding corruption process~\citep{karras2022elucidating}
\begin{equation}
    \vx_t=\vx_0+t\boldsymbol{\epsilon},
    \qquad
    \boldsymbol{\epsilon}\sim\mathcal{N}(0,I),
    \label{eq:ve-process}
\end{equation}
on the zero-center-of-mass subspace~\citep{hoogeboom2022equivariant}.
VEDA adopts this process for 3D molecular generation~\citep{zhang2026veda}.

The categorical state $\vz_t$ is sampled from its time-dependent corruption process, and together with $\vx_t$ forms the noisy molecular input $\gM_t$.
For unconditional generation, training samples $t$ from a log-normal distribution and corrupts categorical entries according to a time-dependent mask rate, with the time and mask schedules specified in \cref{app:base-sampling}.
An ordinary denoising training step forms $\gM_t$ from a clean molecule $\gM_0$ and evaluates $F_\theta(\gM_t,t,\gP)$ once.
The base objective is
\begin{equation}
    \mathcal{L}_{\mathrm{base}}
    =
    \ell_x(D^x_\theta,\vx_0)
    +\ell_z(p^z_\theta,\vz_0),
    \label{eq:base-denoising}
\end{equation}
where $\ell_x$ is the coordinate regression loss and $\ell_z$ collects the atom, bond, and charge classification losses.
At inference, the unconditional base sampler advances coordinates with an Euler step based on the predicted clean coordinates and samples categorical states from a time-dependent transition kernel~\citep{campbell2022continuous,campbell2024generative} (\cref{app:base-sampling}).
For target-aware generation, the protein pocket is observed and held fixed while the ligand is corrupted and denoised conditional on it.
This setting follows the PocketVE corruption process and sampler~\citep{zhang2026pocketve}.
We denote the sampling budget by the number of model evaluations, $\mathrm{NFE}$, and study generation quality at small $\mathrm{NFE}$. For the unconditional samplers, $\mathrm{NFE}$ equals the number of sampling steps.

%% file: sections/4_method.tex
\section{TangentMol: Local Tangent Consistency Across Noise Levels}
\label{sec:method}

Ordinary denoising supervises the clean molecular prediction at each sampled noisy state using \eqref{eq:base-denoising}.
TangentMol augments the base denoising objective with local consistency supervision computed at the same noisy state. We first define the shared log-time tangent and then construct modality-specific coordinate and categorical targets.

\subsection{Log-time tangent at a single noisy state}
\label{sec:single-time-tangent}

Because VE noise levels span several orders of magnitude, we parameterize local tangent supervision by log noise time $s=\log t$.
For the VE training path $\vx_t=\vx_0+t\boldsymbol{\epsilon}$, the sampled coordinate-path direction is $\mathbf{u}:=\mathrm{d}\vx_t/\mathrm{d}t=\boldsymbol{\epsilon}$.
The chain rule gives the joint coordinate--time direction
\begin{equation}
    \left(\frac{\mathrm{d}\vx_t}{\mathrm{d}s},\frac{\mathrm{d}t}{\mathrm{d}s}\right)
    =(t\mathbf{u},t).
    \label{eq:log-time-direction}
\end{equation}
An ordinary forward pass produces the predictions optimized by the loss.
At the same noisy state, one joint JVP of $F_\theta$ along $(t\mathbf{u},t)$ produces reference outputs and head-specific raw tangents:
\begin{align}
    (D_{\mathrm{ref}}^x,Z_{\mathrm{ref}}^z)
        &=F_\theta(\gM_t,t,\gP),\\
    (\tau_x,\tau_z)
        &=
        \operatorname{JVP}_{(\vx_t,t)}F_\theta
        \left[(t\mathbf{u},t)\right].
    \label{eq:joint-jvp}
\end{align}
The categorical state $\vz_t$ and pocket condition $\gP$ are held fixed during the JVP.
The reference outputs equal the ordinary predictions numerically but are detached, together with the tangents, before constructing the targets, so optimization differentiates only through the ordinary forward pass.
All heads share the input direction and JVP computation, and $\tau_z$ collects the tangents of the atom, bond, and charge logits.

The raw tangents have a local consistency interpretation.
For an output head $D$, let $D_s$ be its output along the coordinate--time path and $\tau_D(s)=\mathrm{d}D_s/\mathrm{d}s$ its raw log-time tangent.
For a small offset $a>0$ toward lower noise, Taylor expansion gives
\begin{equation}
    D_{s-a}=D_s-a\tau_D(s)+O(a^2).
    \label{eq:raw-taylor}
\end{equation}
This expansion motivates the direction of the target correction.
After tangent normalization (\cref{sec:coordinate-tangent,sec:logit-tangent}), the targets are directional surrogates rather than exact finite-time predictions. The coordinate and categorical branches construct them in their respective output spaces below.
The logit tangent measures the response to the coordinate--time direction with $\vz_t$ fixed, not a transition of the categorical state.
Thus, logit sCT extends the coordinate tangent construction to categorical heads through the shared JVP. Prediction stability at actual categorical updates is evaluated separately in \cref{app:transition-stability}.

\begin{figure}[t]
\centering
\includegraphics[width=\linewidth]{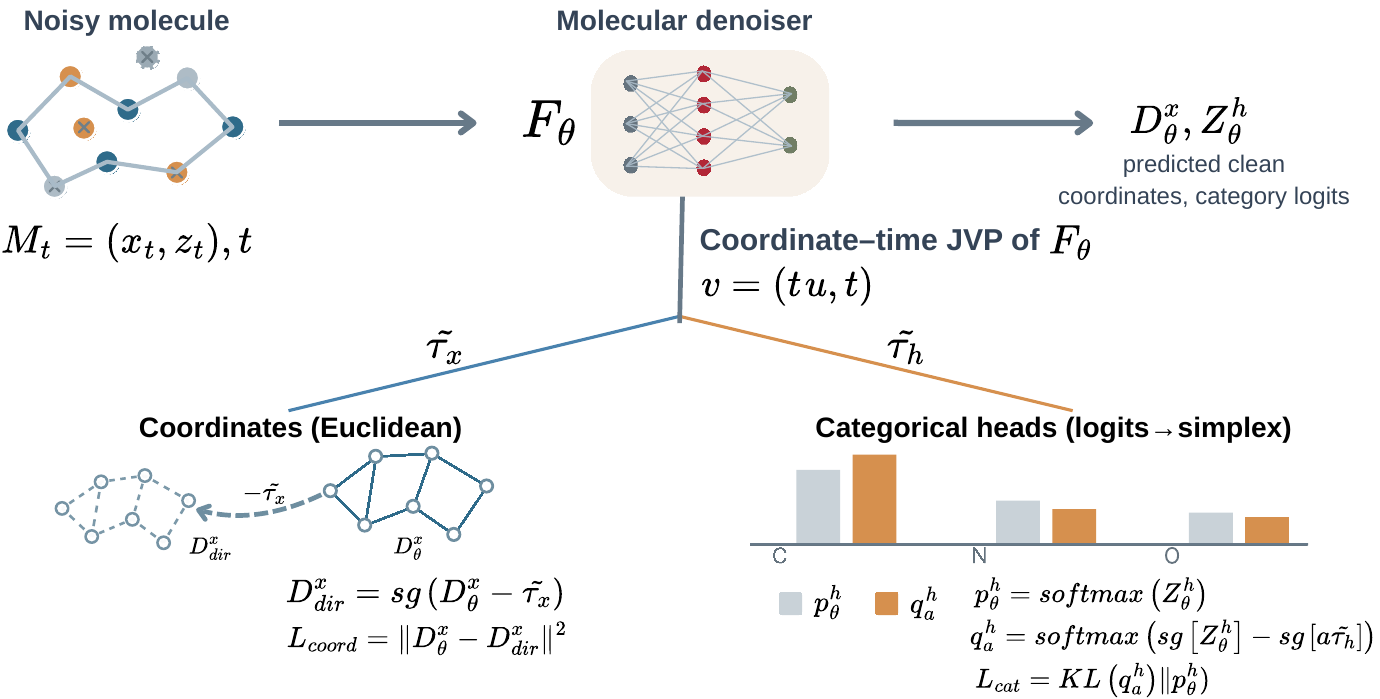}
\caption{\textbf{One mixed noisy state yields modality-specific consistency targets.}
An ordinary network evaluation produces coordinate and categorical predictions, while one joint JVP at the same state maps a shared coordinate--time direction to head-specific output tangents.
The coordinate tangent defines a local target in coordinate-output space, and each categorical tangent defines a probability target through a logit offset and softmax.}
\label{fig:method}
\end{figure}

\subsection{Coordinate tangent consistency}
\label{sec:coordinate-tangent}

Coordinates admit an additive correction directly in their Euclidean output space, so we construct the coordinate target by shifting the clean-coordinate prediction along a stabilized tangent.
Let $\mathcal{M}$ denote the valid-atom mask and let $\operatorname{RMS}_{\mathcal{M}}$ be the molecule-wise RMS over valid scalar coordinates.
We stabilize the raw coordinate tangent by molecule-wise RMS normalization:
\begin{equation}
    \widetilde{\tau}_x
    = \frac{\tau_x}{\operatorname{RMS}_{\mathcal{M}}(\tau_x)+c_x},
    \label{eq:coordinate-tangent-normalization}
\end{equation}
where $c_x>0$ is a fixed stabilization constant.
This preserves the JVP direction while damping its magnitude relative to the RMS and the floor $c_x$.
For the squared coordinate loss, an explicit offset scale is unnecessary because it cancels in the semi-gradient (\cref{app:offset-interpretation}).
We therefore use the stabilized tangent directly to define the directional surrogate target
\begin{equation}
    D^x_{\mathrm{dir}}
    =
    \operatorname{sg}\!\left[
        D_{\mathrm{ref}}^x-\widetilde{\tau}_x
    \right],
    \label{eq:coordinate-virtual-target}
\end{equation}
where $\operatorname{sg}[\cdot]$ denotes stop-gradient.
The coordinate tangent-consistency loss is
\begin{equation}
    \mathcal{L}_{\mathrm{tan}}^x
    =
    \left\|D^x_\theta(\gM_t,t,\gP)-D^x_{\mathrm{dir}}\right\|_{\mathcal{M}}^2.
    \label{eq:coordinate-tangent}
\end{equation}
Its semi-gradient is exactly $2J_{\theta,x}^{\mathsf T}\widetilde{\tau}_x$, following the local tangent form of sCM~\citep{lu2025simplifying}.

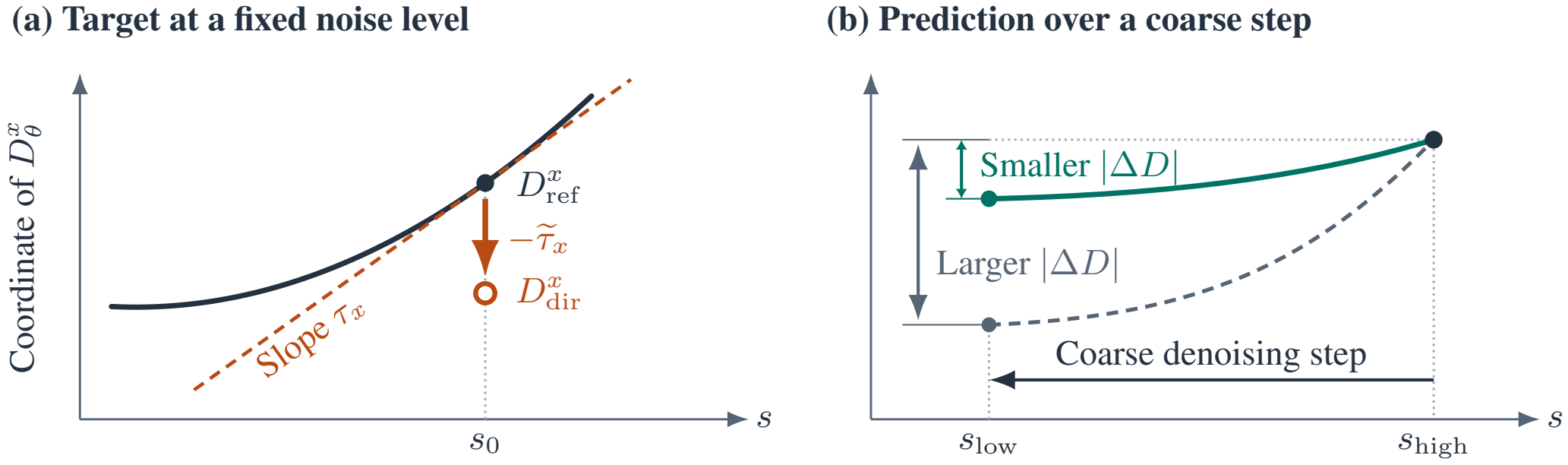
\begin{figure}[htbp]
\centering
\resizebox{\linewidth}{!}{\input{figures/tangent_schematic.tex}}
\caption{One component $D$ of $D_\theta^x$ along $(\vx_{t(s)},t(s))$ at fixed categorical input, with $s=\log t$. (a) The slope $\mathrm{d}D/\mathrm{d}s$ is the corresponding component of the JVP $\tau_x$. At $s_0$, subtracting the RMS-normalized tangent $\widetilde{\tau}_x$ from $D^x_{\rm ref}$ gives $D^x_{\rm dir}$ (\cref{eq:coordinate-tangent-normalization,eq:coordinate-virtual-target}). (b) The flatter teal curve illustrates the stability encouraged by tangent supervision. Over the same coarse step, its $|\Delta D|$ is smaller than that of the dashed curve.}
\label{fig:tangent-schematic}
\end{figure}

\Cref{fig:tangent-schematic} illustrates the target at a single noisy state.

\subsection{Logit tangent consistency for categorical outputs}
\label{sec:logit-tangent}

For categorical predictions, an additive correction in probability space can produce negative entries even if it preserves their sum.
We instead correct the logits and apply softmax, ensuring that each target remains a valid probability distribution.
Let $\mathcal H=\{\mathrm{atom},\mathrm{bond},\mathrm{charge}\}$ index the categorical heads. For each head $h$, let $\Omega_h$ denote its valid entries and $K_{h,j}$ the number of classes for entry $j\in\Omega_h$.
For each entry, we center the raw logit tangent across classes,
$\bar{\tau}_{h,jv} = \tau_{h,jv} - \frac{1}{K_{h,j}}\sum_{w=1}^{K_{h,j}}\tau_{h,jw}$.
This removes the component that shifts all logits equally, which leaves the softmax probabilities unchanged but would otherwise distort the subsequent RMS normalization.
We then stabilize the centered tangent as
\begin{equation}
    \widetilde{\tau}_{h,j}
    = \frac{\bar{\tau}_{h,j}}{\operatorname{RMS}_{v}(\bar{\tau}_{h,j})+c_z}.
    \label{eq:logit-tangent-normalization}
\end{equation}
We apply this normalization separately to the atom, bond, and charge heads, using each head's vocabulary and valid-entry mask.

Unlike the squared coordinate loss, the categorical KL loss yields a semi-gradient that depends on the offset $a$.
We therefore retain $a>0$ to control the categorical target correction and define
\begin{equation}
    q^h_{a,j}
    =
    \softmax\!\left(
        \operatorname{sg}[Z^h_{\mathrm{ref},j}]
        -a\operatorname{sg}[\widetilde{\tau}_{h,j}]
    \right).
    \label{eq:logit-virtual-target}
\end{equation}
After normalization, $a$ sets the size of this logit offset rather than an exact step in log time.
We match the predicted categorical distributions to these targets by aggregating KL losses over valid entries with head-specific weights $\rho_h$. The factor $1/a$ keeps the semi-gradient of order one as $a\to0$:
\begin{equation}
    \mathcal{L}_{\mathrm{tan}}^z
    =
    \sum_{h\in\mathcal H}\rho_h
    \frac{1}{a|\Omega_h|}
    \sum_{j\in\Omega_h}
    \KL\!\left(
        q^h_{a,j}\,\middle\|\,
        \softmax(Z^h_{\theta,j})
    \right).
    \label{eq:logit-tangent}
\end{equation}
Locally, the two losses yield the following parameter semi-gradients, written per valid entry $j\in\Omega_h$ and with coordinate masking and reductions suppressed:
\begin{align}
    g_x &= 2J_{\theta,x}^{\mathsf T}\widetilde{\tau}_x,\\
    g_{h,j} &= J_{\theta,h,j}^{\mathsf T}C(p_{h,j})\widetilde{\tau}_{h,j}+O(a),
    \label{eq:modality-local-updates}
\end{align}
where $p_{h,j}=\softmax(Z^h_{\theta,j})$, $C(p_{h,j})=\operatorname{Diag}(p_{h,j})-p_{h,j}p_{h,j}^{\mathsf T}$ is the softmax Fisher matrix, and $J_{\theta,x}$ and $J_{\theta,h,j}$ are the corresponding parameter Jacobians.
The coordinate semi-gradient maps the stabilized direction through the parameter Jacobian, whereas the categorical semi-gradient first weights that direction by the local simplex geometry.
\Cref{app:categorical-geometry} derives these expressions and explains why we center logit tangents before normalization.

\subsection{Anchored TangentMol objective}
\label{sec:full-objective}

The core TangentMol objective combines denoising and local consistency:
\begin{equation}
    \mathcal{L}_{\mathrm{TangentMol}}
    =
    \mathcal{L}_{\mathrm{base}}
    + \lambda_x\mathcal{L}_{\mathrm{tan}}^x
    + \lambda_z\mathcal{L}_{\mathrm{tan}}^z,
    \label{eq:full-objective}
\end{equation}
where $\mathcal{L}_{\mathrm{base}}$ anchors the predictions to clean molecular data, preventing trivial locally constant solutions that can satisfy the consistency terms alone.
Here $\lambda_z$ is an overall notation-level multiplier. The implementation weights the atom, bond, and charge terms separately through $\rho_h$ in \eqref{eq:logit-tangent}.
Because the JVP-derived targets are detached, optimization requires no higher-order parameter derivatives.
For unconditional generation, we add $\lambda_{\rm cert}\mathcal L_{\rm cert}$ following dParallel~\citep{chen2026dparallel}. The regularizer minimizes entropy only for correctly classified entries:
\[
\mathcal L_{\rm cert}=\sum_{h\in\mathcal H}\operatorname{Reduce}_{j\in\Omega_h}
\left[\mathbf{1}\{\argmax_v p^h_{jv}=y_{h,j}\}\,H(p^h_j)\right].
\]
Here $p^h_j$ is the ordinary forward prediction and $y_{h,j}$ the clean class. This term leaves the JVP targets unchanged (\cref{app:certainty}).
The joint JVP is used only during training, and inference retains the base model and sampler.

%% file: figures/tangent_schematic.tex
\begingroup
\definecolor{tmink}{HTML}{233140}
\definecolor{tmguide}{HTML}{566575}
\definecolor{tmshift}{HTML}{B84B12}
\definecolor{tmflat}{HTML}{007365}
\definecolor{tmgrid}{HTML}{A4AFB7}
\begin{tikzpicture}[x=1pt,y=1pt,>=Latex,
  every node/.style={font=\footnotesize,inner sep=1.5pt,text=tmink},
  axis/.style={draw=tmguide,line width=.55pt,->},
  guide/.style={draw=tmgrid,densely dotted,line width=.6pt},
  response/.style={line width=1.35pt,line cap=round}]
\path[use as bounding box] (0,-16) rectangle (395,108);
\node[anchor=west,font=\small\bfseries] at (0,101) {(a) Target at a fixed noise level};
\node[anchor=west,font=\small\bfseries] at (207,101) {(b) Prediction over a coarse step};
\foreach \x in {19,220}{
  \draw[axis] (\x,0) -- ++(170,0) node[right] {$s$};
  \draw[axis] (\x,0) -- ++(0,88);
}
\node[rotate=90] at (5,44) {Coordinate of $D_\theta^x$};
\draw[guide] (122,0) -- (122,60);
\draw[tmink,response,domain=27:149,samples=55] plot (\x,{60+.71*(\x-122)+.004*(\x-122)^2});
\draw[tmshift,line width=.9pt,dash pattern=on 3pt off 2pt] (48,7.46) -- (159,86.27);
\node[rotate=35.37,text=tmshift] at (78,21) {Slope $\tau_x$};
\fill[tmink] (122,60) circle (2.25pt);
\node[anchor=west] at (128,59) {$D^x_{\rm ref}$};
\draw[tmshift,line width=1.45pt,->] (122,56) -- (122,36);
\node[anchor=west,text=tmshift] at (126,46) {$-\widetilde{\tau}_x$};
\draw[tmshift,fill=white,line width=1.25pt] (122,32) circle (2.45pt);
\node[anchor=west,text=tmshift] at (128,32) {$D^x_{\rm dir}$};
\node[below] at (122,-2) {$s_0$};
\begin{scope}[shift={(220,0)}]
  \draw[guide] (30,0) -- (30,24) (30,71) -- (143,71) -- (143,0);
  \draw[tmguide,line width=1pt,dash pattern=on 3pt off 2pt]
    (30,24) .. controls (81,26) and (111,38) .. (143,71);
  \draw[tmflat,response] (30,56) .. controls (77,57) and (113,62) .. (143,71);
  \draw[tmguide,thin] (8,71) -- (30,71) (8,24) -- (30,24);
  \draw[tmflat,thin] (19,56) -- (30,56);
  \draw[tmguide,<->,line width=.8pt] (12,70) -- (12,25);
  \draw[tmflat,{Latex[length=2.5pt,width=3pt]}-{Latex[length=2.5pt,width=3pt]},line width=.8pt] (23,71) -- (23,56);
  \fill[tmguide] (30,24) circle (1.9pt);
  \fill[tmflat] (30,56) circle (2.1pt);
  \fill[tmink] (143,71) circle (2.25pt);
  \node[anchor=west,text=tmflat] at (26,64) {Smaller $|\Delta D|$};
  \node[anchor=west,text=tmguide] at (15,39) {Larger $|\Delta D|$};
  \draw[tmink,->,line width=.8pt] (143,10) -- (30,10);
  \node at (86.5,16) {Coarse denoising step};
  \node[below] at (30,-2) {$s_{\rm low}$};
  \node[below] at (143,-2) {$s_{\rm high}$};
\end{scope}
\end{tikzpicture}%
\endgroup

%% file: sections/5_experiments.tex
\section{Experiments}
\label{sec:experiments}

\begin{table}[t]
\centering
\caption{Matched-budget operating points on QM9 (8 NFE) and GEOM-Drugs (16 NFE).
TangentMol ($\frac{1}{2}$ NFE) uses 4 steps on QM9 and 8 steps on GEOM-Drugs.
Bold marks the best matched-budget result among methods evaluated with our pipeline.
QM9 TangentMol entries are means over three training runs; standard deviations and all other budgets are given in \cref{tab:main-results,tab:geom-results}.
A dash denotes an unavailable result.}
\label{tab:main-lownfe}
\renewcommand{\arraystretch}{0.88}
\resizebox{\linewidth}{!}{%
\begin{tabular}{lcccccccc}
\toprule
& \multicolumn{4}{c}{QM9, 8 NFE} & \multicolumn{4}{c}{GEOM-Drugs, 16 NFE} \\
\cmidrule(lr){2-5}\cmidrule(lr){6-9}
Method & \shortstack{Conn.\\valid.\ $\uparrow$} & \shortstack{Mol.\\stab.\ $\uparrow$} & FCD $\downarrow$ & Strain $\downarrow$ & \shortstack{Conn.\\valid.\ $\uparrow$} & \shortstack{Mol.\\stab.\ $\uparrow$} & FCD $\downarrow$ & Strain $\downarrow$ \\
\midrule
FlowMol2 & 72.8 & 68.3 & 1.74 & 44.10 & 31.3 & 33.4 & 29.31 & 137.14 \\
FlowMol3 & \dashcell & \dashcell & \dashcell & \dashcell & 56.3 & 55.7 & 27.17 & 244.08 \\
VEDA & 43.9 & 36.9 & 2.98 & 235.42 & 31.7 & 26.5 & 36.60 & 265.20 \\
VEDA-FS & 92.7 & 91.6 & 4.15 & 19.61 & \textbf{85.6} & 87.2 & 28.60 & 39.10 \\
TangentMol & \textbf{93.3} & \textbf{94.1} & \textbf{0.99} & \textbf{17.67} & 85.4 & \textbf{92.1} & \textbf{13.50} & \textbf{32.90} \\
TangentMol ($\frac{1}{2}$ NFE) & 79.3 & 78.1 & 1.41 & 52.86 & 64.4 & 67.3 & 21.70 & 84.10 \\
\midrule
\multicolumn{9}{l}{\textit{Reference, 100 NFE}} \\
SemlaFlow & 99.5 & 99.6 & 1.50 & 14.70 & 92.0 & 98.1 & 6.06 & 65.06 \\
VEDA & 99.9 & 99.9 & 1.60 & 8.58 & 96.8 & 97.8 & 28.40 & 12.60 \\
\bottomrule
\end{tabular}}
\end{table}

\begin{figure*}[!t]
\centering
\includegraphics[trim=4bp 7bp 7bp 0bp,clip,width=.96\textwidth]{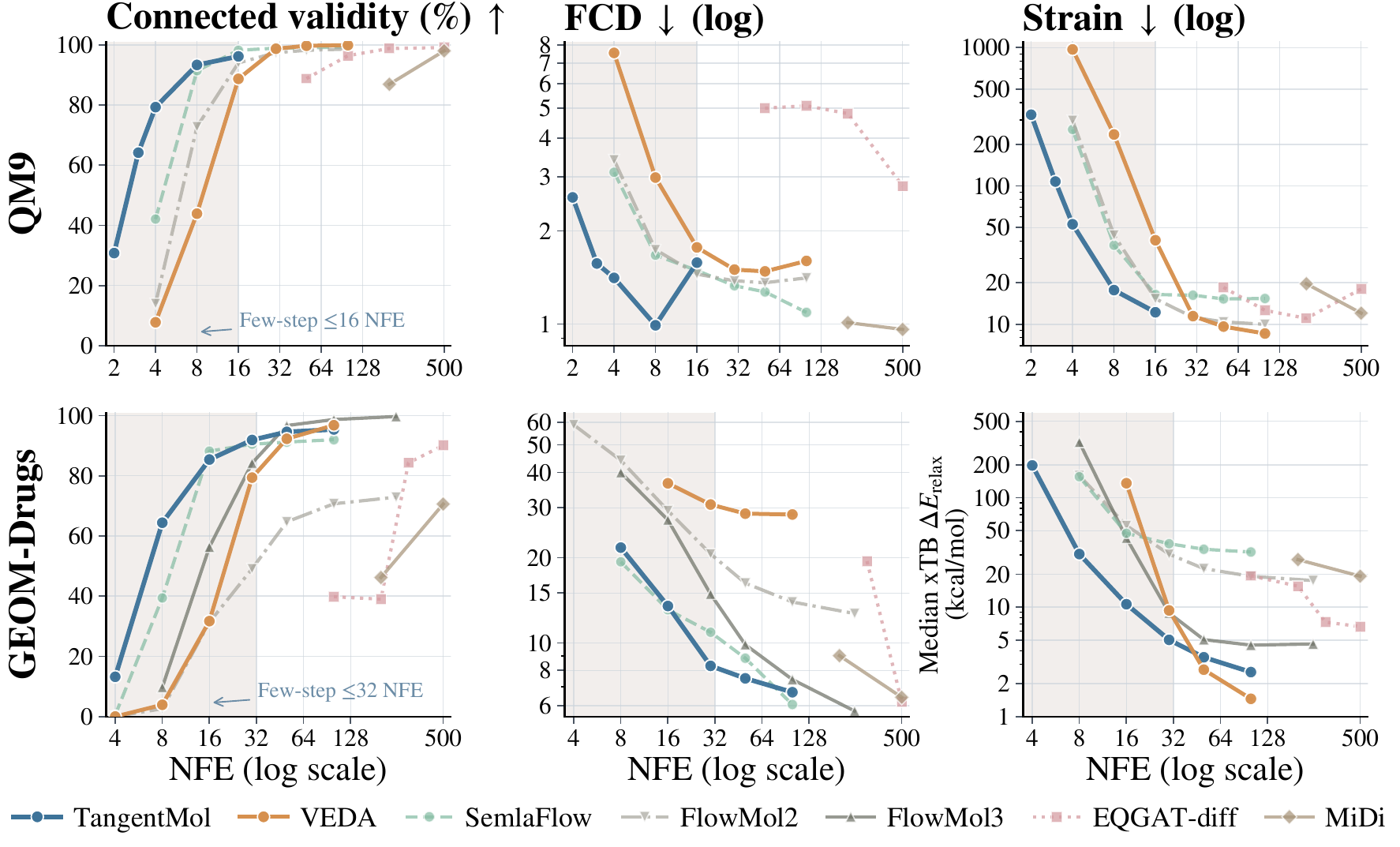}
\caption{\textbf{Quality--efficiency curves across datasets.}
The top row shows QM9 and the bottom row shows GEOM-Drugs. 
Both rows plot connected validity and FCD against NFE, and the right panels show QM9 strain and GEOM-Drugs median GFN2-xTB $\Delta E_{\mathrm{relax}}$, respectively.}
\label{fig:low-nfe-curves}
\end{figure*}

\subsection{Experimental setup}
\label{sec:setup}
\paragraph{Datasets and backbones.}
We evaluate unconditional generation on QM9~\citep{ramakrishnan2014quantum} and GEOM-Drugs~\citep{axelrodgeom2022}, and pocket-conditioned generation on CrossDocked2020~\citep{francoeur20203d}.
For unconditional generation, TangentMol follows VEDA with the SemlaFlow backbone and VE/annealed denoising parameterization~\citep{irwin2025semlaflow,zhang2026veda}, and the pocket-conditioned model follows PocketVE with the TAGMol backbone~\citep{dorna2024tagmol,zhang2026pocketve}.
For unconditional generation, we also construct VEDA-FS, a few-step training configuration of VEDA that uses Muon~\citep{jordan2024muon}, removes coordinate preconditioning and self-conditioning, and serves as the same-configuration reference for TangentMol (\cref{sec:ablation}).
The additional JVP increases training time by $1.71\times$ on QM9 and $1.43\times$ on GEOM-Drugs on a single A100 (19.8 vs.\ 11.6 h and 103.5 vs.\ 72.2 h).
Full training settings are given in \cref{app:training-hyperparameters}.
We also test FlowMol3 on QM9 (\cref{sec:flowmol3-transfer}).

\begin{figure*}[!t]
\centering
\includegraphics[trim=3bp 3bp 3bp 3bp,clip,width=\textwidth]{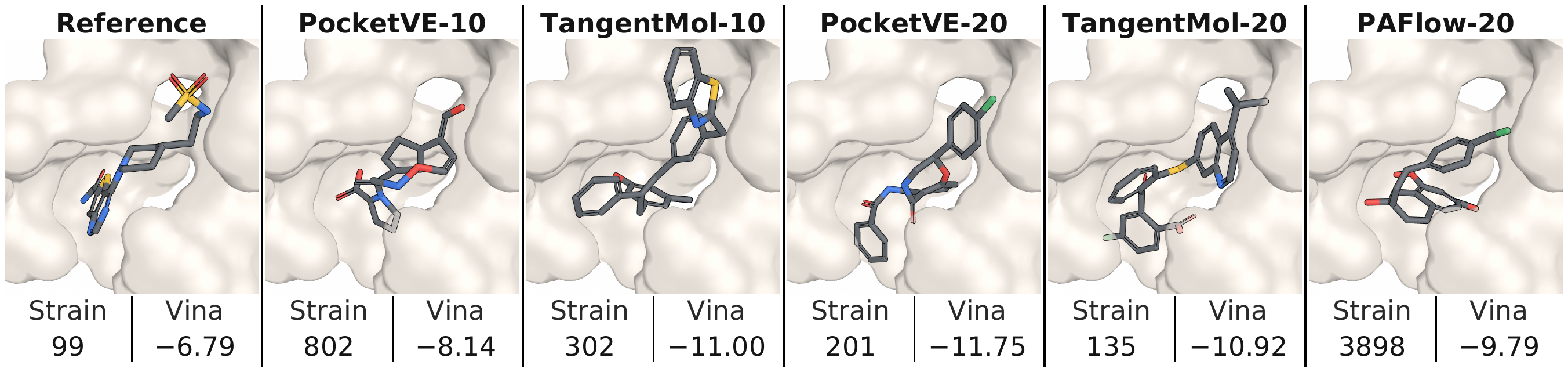}
\caption{\textbf{CrossDocked case study} (PDB 5D7N, chain D).
The panels show the reference ligand and examples generated by PocketVE and TangentMol at 10 and 20 steps and by PAFlow at 20 steps in the same pocket.
Strain is the GenBench3D MMFF94s strain; Vina is the AutoDock Vina docking score (Vina Dock). Lower values are better for both.}
\label{fig:case-study}
\end{figure*}

\paragraph{Sampling protocol.}
On QM9, we evaluate 2, 3, 4, 8, and 16 sampling steps with the generalized-arcsin scheduler~\citep{zhang2026pocketve} and temperature $0.9$.
On GEOM-Drugs, we evaluate 4, 8, 16, 30, 50, and 100 steps.
At each sampling budget, we generate 10,000 molecules on QM9 and 1,000 on GEOM-Drugs. Baseline models use their default sampling settings.

\paragraph{Metrics.}
We report connected validity, molecule stability, FCD, energy, and strain in the main text, and the appendix additionally reports validity and optimized RMSD.
Fr\'echet ChemNet Distance (FCD; lower is better) measures distributional fidelity to the test-set molecules~\citep{preuer2018frechet}. Validity and stability assess chemical structure, while energy, strain~\citep{halgren1996merck}, and optimized RMSD characterize conformational quality.
Target-aware evaluation additionally measures pocket compatibility and predicted binding affinity.

\subsection{Main low-NFE results}
\label{sec:main-results}

\Cref{fig:low-nfe-curves} traces quality across sampling budgets, and \cref{tab:main-lownfe} reports matched-budget operating points. Full results are given in \cref{app:qm9-geom-tables,app:geom-baselines}.
On QM9, TangentMol attains lower FCD than VEDA at every shared budget.
At 8 steps, it improves all four metrics in \cref{tab:main-lownfe} over every baseline evaluated with our pipeline, and with only 4 steps it still exceeds 8-step VEDA on all four.
On GEOM-Drugs at 16 steps, TangentMol improves all four metrics over VEDA, FlowMol2, and FlowMol3, and its 8-step results already exceed these three 16-step baselines.
The separate GFN2-xTB evaluation~\citep{nikitin2025geom} likewise finds a lower median relaxation energy gap at 16 steps (10.63 versus 135.72 for VEDA; \cref{fig:low-nfe-curves,tab:geom-baselines}).
Against VEDA-FS, TangentMol mainly improves distributional fidelity, lowering FCD from 4.15 to 0.99 on QM9 and from 28.60 to 13.50 on GEOM-Drugs.
On GEOM-Drugs, VEDA-FS already accounts for most of the connected-validity gain over VEDA, and TangentMol further raises molecule stability from 87.2\% to 92.1\%.


\subsection{Target-aware generalization}
\label{sec:target-aware-generality}

We further evaluate TangentMol on pocket-conditioned generation using CrossDocked, with PocketVE as the base target-aware generator~\citep{zhang2026pocketve}.
Both models use the same generalized-arcsin scheduler.
Table~\ref{tab:crossdocked-results} reports the classifier-free-guidance setting ($\mathrm{CFG}=5$), together with TargetDiff~\citep{guan2023d}, IPDiff~\citep{huang2024protein}, and PAFlow~\citep{zhou2025prior} baselines.
At 10 steps, TangentMol raises GenBench3D~\citep{baillif2024benchmarking} Validity3D from 36.78\% to 60.77\% and the clash-free rate from 81.17\% to 90.90\%, while reducing median strain energy from 1,201.5 to 289.4.
These gains persist through 50 steps, where TangentMol achieves the highest Validity3D (84.36\%) and lowest median strain (111.5) in \cref{tab:crossdocked-results}.
It also brings generated ligands closer to the reference distribution: at 10, 20, and 30 steps it lowers the local, all-pair, and C--C distance JSDs and the atom-type JS divergence relative to PocketVE, and at 10 steps it is below IPDiff and PAFlow on all four (\cref{tab:crossdocked-jsd}).
Without guidance, TangentMol outperforms PocketVE in molecular stability at all five sampling budgets and in Validity3D at four of five, but has lower QED and less favorable Vina scores throughout (\cref{app:crossdocked-results}).
The shared backbone and one network call per step give TangentMol and PocketVE the same theoretical per-step sampling time. Sampling 10,000 ligands with TangentMol takes 27.74~s at 10 steps, versus 1,382.5~s for 1000-step TargetDiff~\citep{zhang2026pocketve} and 86.8~s and 203.7~s for 20- and 50-step PAFlow, respectively (\cref{app:crossdocked-results}).
\begin{table}[!t]
\centering
\caption{Pocket-conditioned generation on CrossDocked with $\mathrm{CFG}=5$.
Validity3D and clash-free rate are GenBench3D metrics reported as percentages. Strain, AutoDock Vina~\citep{trott2010autodock,eberhardt2021autodock} score, and Vina min are medians (lower is better).
Bold marks the better value within each matched-step PocketVE/TangentMol pair.}
\label{tab:crossdocked-results}
\scriptsize
\renewcommand{\arraystretch}{0.88}
\resizebox{\linewidth}{!}{%
\begin{tabular}{lcccccccc}
\toprule
Method & Steps & Validity3D $\uparrow$ & \shortstack{Clash-\\free $\uparrow$} & Strain $\downarrow$ & QED $\uparrow$ & SA $\uparrow$ & \shortstack{Vina\\score $\downarrow$} & \shortstack{Vina\\min $\downarrow$} \\
\midrule
TargetDiff & 1000 & 75.65  & 86.41 & 306.0   & 0.48 & 0.58 & -6.30 & -6.83 \\
IPDiff     & 1000 & 61.86  & 91.27 & 1,248.7 & 0.53 & 0.59 & -7.01 & -7.48 \\
PAFlow     & 50  & 38.93  & 96.38 & 1,994.0 & 0.49 & 0.57 & -8.89 & -8.97 \\
PAFlow     & 20  & 22.86 & 96.70 & 3,885.1 & 0.47 & 0.57 & -8.47 & -8.35 \\
\midrule
PocketVE   & 10  & 36.78 & 81.17 & 1,201.5 & 0.52 & 0.61 & -6.29 & -6.72 \\
TangentMol & 10  & \textbf{60.77} & \textbf{90.90} & \textbf{289.4} & \textbf{0.58} & \textbf{0.66} & \textbf{-6.49} & \textbf{-6.78} \\
PocketVE   & 20  & 52.64 & 90.30 & 388.5   & 0.59 & 0.66 & \textbf{-7.29} & \textbf{-7.67} \\
TangentMol & 20  & \textbf{74.58} & \textbf{92.64} & \textbf{156.4} & \textbf{0.61} & \textbf{0.69} & -7.15 & -7.48 \\
PocketVE   & 30  & 62.89 & 91.54 & 234.0   & 0.60 & 0.68 & \textbf{-7.50} & \textbf{-7.84} \\
TangentMol & 30  & \textbf{77.37} & \textbf{93.07} & \textbf{127.0} & \textbf{0.61} & \textbf{0.71} & -7.29 & -7.57 \\
PocketVE   & 50 & 71.96 & 92.44 & 156.0 & 0.62 & 0.71 & \textbf{-7.55} & \textbf{-7.88} \\
TangentMol & 50 & \textbf{84.36} & \textbf{94.08} & \textbf{111.5} & 0.62 & \textbf{0.73} & -7.49 & -7.75 \\
\bottomrule
\end{tabular}}
\end{table}

\Cref{fig:case-study} shows an illustrative pocket, where TangentMol ligands have lower strain than PocketVE ligands at both 10 and 20 steps and than the 20-step PAFlow ligand.

\begin{table}[!t]
    \centering
    \caption{Ablations of training settings and loss terms. VEDA uses a different sampler from \cref{tab:main-lownfe}. Within each dataset, all VEDA-FS variants share training settings and a sampler. TangentMol combines both tangents with certainty regularization. On QM9, TangentMol averages three training runs, while each single-tangent variant with certainty uses one. Dashes indicate untrained variants or unavailable FCD. See \cref{app:ablation-full} for full results.}
    \label{tab:ablation}
    \renewcommand{\arraystretch}{0.88}
\resizebox{\linewidth}{!}{%
    \begin{tabular}{lcccccccc}
    \toprule
    & \multicolumn{4}{c}{QM9, 4 NFE} & \multicolumn{4}{c}{GEOM-Drugs, 8 NFE} \\
    \cmidrule(lr){2-5}\cmidrule(lr){6-9}
    Configuration / objective & \shortstack{Conn.\\valid.\ $\uparrow$} & \shortstack{Mol.\\stab.\ $\uparrow$} & FCD $\downarrow$ & Strain $\downarrow$ & \shortstack{Conn.\\valid.\ $\uparrow$} & \shortstack{Mol.\\stab.\ $\uparrow$} & FCD $\downarrow$ & Strain $\downarrow$ \\
    \midrule
    VEDA & 2.9 & 1.4 & 10.52 & 5540.85 & 22.6 & 17.2 & \dashcell & 480.90 \\
    VEDA-FS & 53.3 & 49.1 & 6.54 & 128.30 & 46.5 & 45.3 & 39.40 & 113.60 \\
    \midrule
    VEDA-FS + certainty & 66.5 & 62.0 & 5.96 & 109.68 & \dashcell & \dashcell & \dashcell & \dashcell \\
    VEDA-FS + coordinate tangent & 74.8 & 73.6 & \textbf{1.38} & 56.25 & 47.6 & 47.2 & 26.50 & 123.10 \\
    VEDA-FS + logit tangent & 63.8 & 59.4 & 4.36 & 115.91 & \dashcell & \dashcell & \dashcell & \dashcell \\
    VEDA-FS + coordinate + certainty & 77.6 & 76.4 & 1.38 & 56.00 & \dashcell & \dashcell & \dashcell & \dashcell \\
    VEDA-FS + logit + certainty & 64.0 & 60.7 & 5.02 & 98.94 & \dashcell & \dashcell & \dashcell & \dashcell \\
    VEDA-FS + both tangent terms & 78.3 & 77.9 & \textbf{1.38} & 53.80 & 52.8 & 54.3 & 25.80 & 100.40 \\
    TangentMol & \textbf{79.3} & \textbf{78.1} & 1.41 & \textbf{52.86} & \textbf{64.4} & \textbf{67.3} & \textbf{21.70} & \textbf{84.10} \\
    \bottomrule
    \end{tabular}}
\end{table}

\subsection{What makes TangentMol work?}
\label{sec:ablation}
On QM9 and GEOM-Drugs, incorrect atom-type and bond predictions coincide with larger geometric errors at intermediate noise levels (\cref{fig:conditional-geometry-gap}). For VEDA on GEOM-Drugs at $t=1.5$, the mean absolute bond-length error is $0.642$~\AA{} higher for misclassified bonds than for correctly classified bonds (\cref{app:conditional-diagnostic}). This association motivates joint supervision of geometry and categorical predictions.

\paragraph{Configuration and objective effects.}
\Cref{tab:ablation} distinguishes the effect of VEDA-FS's training configuration from that of the tangent objectives. On QM9, the configuration changes raise 4-step connected validity from 2.9\% to 53.3\% and reduce strain from 5540.85 to 128.30. Muon~\citep{jordan2024muon} mainly reduces energy and strain, while removing coordinate preconditioning and self-conditioning gives the larger validity gains (\cref{tab:qm9-ablation-full}).
With VEDA-FS fixed, the coordinate tangent gives the largest FCD reduction on both datasets: from 6.54 to 1.38 on QM9 and from 39.40 to 26.50 on GEOM-Drugs. On QM9, it also raises connected validity from 53.3\% to 74.8\%. Adding the logit tangent raises connected validity to 78.3\% and molecule stability from 73.6\% to 77.9\%. On GEOM-Drugs, the full model further lowers FCD to 21.70 and raises connected validity from 46.5\% to 64.4\%. At 30 or more steps on GEOM-Drugs, VEDA-FS attains slightly higher validity and lower energy and strain, while TangentMol retains lower FCD (6.70 versus 16.00 at 100 steps; \cref{tab:geom-ablation-full}).

The completed QM9 factorial shows that the contribution of the logit tangent depends on the accompanying objectives. With certainty enabled, adding the logit tangent to the coordinate term raises 4-NFE connected validity and molecule stability by 1.7 percentage points each. Adding it to certainty alone lowers FCD from 5.96 to 5.02 but reduces connected validity from 66.5\% to 64.0\%. On GEOM-Drugs at 16 NFE, the logit tangent lowers FCD from 14.50 to 12.20 while connected validity falls from 81.5\% to 76.8\%. Certainty then raises validity to 85.4\% with FCD 13.50, improving both over coordinate supervision alone. Full results are in \cref{tab:qm9-ablation-full,tab:geom-ablation-full}.

\paragraph{Categorical prediction stability.}
At actual categorical input changes, the logit tangent improves atom prediction stability in all 12 tested settings. Bond results are mixed on QM9, and both agreement and JS divergence worsen on GEOM-Drugs (\cref{app:transition-stability}). Removing only bond logit-sCT lowers 4-NFE QM9 connected validity by 1.7 percentage points and molecule stability by 2.4 points (\cref{app:bond-logit-ablation}).

\paragraph{Training cost and normalization.}
Extra training time alone does not explain the gains: continuing VEDA-FS to 520 epochs, beyond TangentMol's $1.71\times$ training-time cost, raises 4-step connected validity only to 57.2\% and lowers FCD only to 6.08.
At 4 steps, FCD rises from 1.41 to 2.93 without molecule-wise RMS normalization and remains at 2.90 after matching the mean target displacement, highlighting the importance of per-molecule scaling (\cref{app:extra-ablations}).



\subsection{Transfer to flow matching on QM9}
\label{sec:flowmol3-transfer}

We adapt TangentMol to FlowMol3's prior-to-data path~\citep{dunn2026flowmol3}. With $s=\log(1-t)$, the coordinate--time JVP direction is $-(1-t)(\vx_{\rm data}-\vx_{\rm prior},1)$. We retain RMS normalization and apply the logit tangent and certainty losses only to still-masked entries.

\noindent\begin{minipage}[t]{0.43\linewidth}
\vspace{0pt}
With the same adjusted training recipe, TangentMol improves connected validity, molecular stability, and FCD at all three budgets (\cref{tab:flowmol3-transfer-main}). At 4 NFE, validity and stability rise by 7.5 and 10.4 percentage points, and median strain falls by more than half. At 16 NFE, strain rises from 10.2 to 12.0. \Cref{app:flowmol3-transfer} gives the original recipe and higher-NFE results.
\end{minipage}\hfill
\begin{minipage}[t]{0.54\linewidth}
\vspace{0pt}
\centering
\captionsetup{font=footnotesize}
\captionof{table}{FlowMol3 on QM9. Validity and stability are percentages. Strain is the median.}
\label{tab:flowmol3-transfer-main}
\footnotesize
\setlength{\tabcolsep}{2pt}
\begin{tabular*}{\linewidth}{@{\extracolsep{\fill}}rlrrrr@{}}
\toprule
NFE & Model & Valid.$\uparrow$ & Stab.$\uparrow$ & FCD$\downarrow$ & Strain$\downarrow$ \\
\midrule
4 & FlowMol3 & 55.4 & 46.5 & 2.01 & 81.0 \\
 & + TangentMol & \textbf{62.9} & \textbf{56.9} & \textbf{1.48} & \textbf{39.0} \\
\midrule
8 & FlowMol3 & 82.8 & 78.6 & 1.38 & 18.5 \\
 & + TangentMol & \textbf{86.9} & \textbf{84.0} & \textbf{1.13} & \textbf{15.6} \\
\midrule
16 & FlowMol3 & 94.8 & 93.1 & 1.25 & \textbf{10.2} \\
 & + TangentMol & \textbf{96.4} & \textbf{95.4} & \textbf{1.09} & 12.0 \\
\bottomrule
\end{tabular*}
\end{minipage}

%% file: sections/6_conclusion.tex
\section{Limitations and Future Work}
\label{sec:limitations}
Local tangents can miss sharp changes across noise levels. RMS normalization rescales the tangent separately for each molecule, so the target specifies a correction direction without predicting how far the output will move over a given sampling step.
The JVP holds categorical inputs fixed. Across actual categorical updates, atom predictions become more stable in all tested settings, while bond stability varies by dataset and metric (\cref{app:transition-stability}).

The joint JVP increases training cost, and new backbones can require retuning loss weights and normalization constants. Gains are largest at low NFE. At higher NFE, FlowMol3 validity saturates and the coordinate tangent can increase strain. On unguided CrossDocked, TangentMol improves molecular stability over PocketVE at every tested budget but yields lower QED and less favorable Vina scores (\cref{app:crossdocked-results}).

\section{Conclusion}
\label{sec:conclusion}
TangentMol uses one log-time JVP at a single noisy state to jointly supervise coordinate and categorical predictions.
On GEOM-Drugs, 8-step TangentMol outperforms 16-step VEDA, FlowMol2, and FlowMol3 on connected validity, molecular stability, FCD, and strain.
The few-step gains extend to QM9, pocket-conditioned generation on CrossDocked, and flow matching with FlowMol3, without changing the inference architecture or sampler.

%% file: sections/A_appendix.tex
\section{Appendix}
\label{app:appendix}

\subsection{Training hyperparameters}
\label{app:training-hyperparameters}

\Cref{tab:training-hyperparameters} summarizes the principal training and TangentMol hyperparameters for the unconditional and pocket-conditioned experiments.
Parameters not listed in the table follow the corresponding SemlaFlow- or PocketVE-compatible implementation.
The generalized-arcsin parameters listed below describe the TangentMol/PocketVE sampling configurations.
We parameterize the categorical mask rate as
$m(t)=\left[(\log t-\log t_{\min})/(\log t_{\max}-\log t_{\min})\right]^\alpha$
for $t\in[t_{\min},t_{\max}]$.

\begin{table}[H]
\centering
\caption{Training hyperparameters for the QM9, GEOM-Drugs, and pocket-conditioned CrossDocked experiments.}
\label{tab:training-hyperparameters}
\small
\setlength{\tabcolsep}{9pt}
\begin{tabular}{lccc}
\toprule
Hyperparameter & QM9 & GEOM-Drugs & CrossDocked  \\
\midrule
Training budget & 300 epochs & 200 epochs & $400{,}000$ steps \\
Optimizer & Muon & Muon & Muon \\
Learning rate & $2\times10^{-3}$ & $2\times10^{-3}$ & $10^{-3}$ \\
Optimizer warm-up steps & 2,000 & 10,000 & none \\
Batch cost & 4,096 & 4,096 & \dashcell \\
Batch size & \dashcell & \dashcell & 4 \\
Bond-loss weight & 0.5 & 1.0 & 0 \\
Mask-rate exponent $\alpha$ & 0.5 & 1.0 & 1.0 \\
Coordinate consistency weight $\lambda_x$ & 4.0 & 1.0 & 0.03 \\
Categorical consistency weight $\lambda_z$ & 1.0 & 1.0 &  1.0\\
Head weights $\rho_h$ (atom, bond, charge) & (0.2,0.5,1.0)  & (0.2,1.0,1.0) & (1,0,-) \\
Time parameterization & log & log & log \\
Categorical offset $a$ & 0.1 & 0.1 & 0.1 \\
Coordinate normalization constant $c_x$ & 0.1 & 0.1 & 0.1 \\
Categorical normalization constant $c_z$ & 0.1 & 0.1 & 0.1 \\
Tangent warm-up steps $(K_x,K_z)$ & $(2{,}000,2{,}000)$ & $(10{,}000,10{,}000)$ & $(10{,}000,10{,}000)$ \\
Certainty weight & 1.0 & 0.3 & 0 \\
Generalized-arcsin coefficient $\beta$ & 2.85 & 2.85 & 2.2 \\
Generalized-arcsin exponent $p$ & 0.563 & 0.563 & 0.57 \\
\bottomrule
\end{tabular}
\end{table}

\paragraph{Hyperparameter selection and loss-weight notation.}
During development, we compared several coordinate consistency weights and used $\lambda_x=4$ for QM9 and $\lambda_x=1$ for GEOM-Drugs in the reported experiments. We did not perform a joint $4\times4$ grid search over the consistency weight and offset.
The overall multiplier $\lambda_z=1$ is implemented through the separate atom, bond, and charge weights $\rho_h$ listed in \cref{tab:training-hyperparameters}, with no additional shared categorical-weight parameter.
We fixed $a=0.1$ across the three datasets. For the squared coordinate loss, the offset cancels exactly from the semi-gradient. For the categorical loss, dividing by $a$ cancels the leading-order change in target probabilities; the $O(a)$ term in \eqref{eq:modality-local-updates} retains the finite-offset dependence. We did not perform an offset-sensitivity sweep.
The FlowMol3 transfer uses a path-specific configuration, detailed in \cref{app:flowmol3-transfer}.

\subsection{Base corruption and sampling process}
\label{app:base-sampling}

For the unconditional QM9 and GEOM-Drugs models, training draws the coordinate noise time from
$\log t\sim\mathcal{N}(-1.26,1.41^2)$ and forms $\vx_t$ using \eqref{eq:ve-process}.
At this time, each atom or bond category is retained from the clean molecule or replaced by a prior-sampled category according to the mask rate $m(t)$ defined above; $m(t)$ is clipped to its endpoint values outside $[t_{\min},t_{\max}]$.
The pocket-conditioned experiment retains the PocketVE corruption process~\citep{zhang2026pocketve}.

For TangentMol's unconditional inference with $K$ sampling steps, the generalized-arcsin scheduler places the noise times on a descending grid; VEDA baseline results use its native scheduler except in the controlled ablation.
With $w_i=1-i/K$, its grid is
\begin{equation}
    u_i=(1-\beta)w_i+\beta\frac{2}{\pi}\arcsin(w_i^p),
    \qquad
    t_i=\exp\!\left(\log t_{\min}+u_i(\log t_{\max}-\log t_{\min})\right),
    \label{eq:app-gen-arcsin-grid}
\end{equation}
where $\beta$ and $p$ are given in \cref{tab:training-hyperparameters}.
For a reverse interval $\Delta_i=t_i-t_{i+1}$ without scheduled noise injection, the coordinate Euler predictor is
\begin{equation}
    \vx_{i+1}
    =\vx_i+\Delta_i\frac{D^x_\theta(\gM_i,t_i,\gP)-\vx_i}{t_i}.
    \label{eq:app-coordinate-euler}
\end{equation}
When the base sampler injects noise before a step, the same predictor is evaluated at the resulting state and noise time.

The categorical update is stochastic rather than an Euler step on logits.
For each current atom or bond category $k$, the base sampler forms an Euler transition row from a time-dependent jump-rate matrix $Q_{\theta,t_i}$,
$\Pi_i(k,\cdot)\simeq\delta_k+\Delta_i Q_{\theta,t_i}(k,\cdot)$, and samples the next category from that row.
The rates use the predicted clean-category probabilities, $m(t_i)$, and its derivative. If an Euler interval assigns more than unit mass off the diagonal, the implementation rescales that row before assigning the remaining mass to the current category.
These coordinate and categorical updates use the same model evaluation and are unchanged by TangentMol.

\subsection{Notation and masking conventions}
\label{app:notation}

For a batch of padded molecules, $r_i=1$ denotes a real atom and $r_i=0$ denotes padding.
Coordinate losses are averaged over valid atoms and coordinate dimensions.
Atom and charge categorical losses are averaged over valid atoms.
Bond losses are averaged over valid unordered atom pairs, or over the corresponding symmetric entries when the implementation stores a full adjacency tensor.
In every case, padding entries are excluded from both the denoising and TangentMol consistency losses.

The JVP returns each head's output at the evaluation point (its reference prediction) and its raw directional derivative.
We use detached copies of these reference quantities to form the consistency targets; the ordinary forward predictions remain attached for the base and consistency losses.
EMA parameters, when maintained for sampling, are not used to construct the TangentMol consistency target.

\subsection{TangentMol training algorithm}
\label{app:algorithm}

\begin{algorithm}[h]
\caption{One TangentMol training update}
\label{alg:tangentmol}
\begin{algorithmic}[1]
\REQUIRE Clean molecule $\gM_0$, optional pocket $\gP$, model $F_\theta$, optimizer, training step $k$
\STATE Sample time $t$ and construct $\gM_t$ using the dataset-specific training corruption; let $\mathbf{u}=\mathrm{d}\vx_t/\mathrm{d}t$ (for VE corruption, $\vx_t=\vx_0+t\boldsymbol{\epsilon}$ and $\mathbf{u}=\boldsymbol{\epsilon}$).
\STATE Evaluate the ordinary prediction $F_\theta(\gM_t,t,\gP)$ and compute $\mathcal{L}_{\mathrm{base}}$.
\STATE At the same state, compute the log-time joint JVP along $(t\mathbf{u},t)$ with respect to $(\vx_t,t)$, holding $\vz_t$ and $\gP$ fixed, to obtain reference outputs and raw tangents as in \eqref{eq:joint-jvp}.
\STATE Detach the JVP reference outputs and tangents; normalize each tangent and apply its warm-up at step $k$.
\STATE Form the coordinate and categorical targets in \eqref{eq:coordinate-virtual-target} and \eqref{eq:logit-virtual-target}, then evaluate the masked consistency losses using the ordinary predictions.
\STATE Combine the losses using \eqref{eq:training-objective} and \eqref{eq:app-certainty-loss}, then update $\theta$.
\end{algorithmic}
\end{algorithm}

\subsection{Offset and log-time interpretation of TangentMol}
\label{app:offset-interpretation}

This section distinguishes the raw Taylor motivation from the stabilized direction and virtual targets used by the implementation.

\paragraph{Raw tangent and stabilized surrogate.}
Let $s=\log t$ denote the scalar coordinate in which consistency is enforced.
Define
\begin{equation}
    D_s := D(\vx_{t(s)},t(s)),
    \qquad
    \tau_s := \frac{\mathrm{d}D_s}{\mathrm{d}s},
    \label{eq:app-consistency-coordinate}
\end{equation}
where $\tau_s$ is the raw log-time tangent.
The first-order expansion for a small backward log-time displacement $a>0$ is
\begin{equation}
    D_{s-a}=D_s-a\tau_s+O(a^2).
    \label{eq:app-finite-taylor}
\end{equation}
The actual training target includes both normalization and warm-up. For the coordinate branch, we write these operations explicitly as
\begin{equation}
    \widehat{\tau}_s
    =\frac{\tau_s}{\operatorname{RMS}_{\mathcal{M}}(\tau_s)+c_x},
    \qquad
    \widetilde{\tau}_s=\gamma(k)\widehat{\tau}_s,
    \qquad
    \gamma(k)=\min\!\left(1,\frac{k+1}{K_{\mathrm{warm}}}\right).
    \label{eq:app-normalized-tangent}
\end{equation}
Here $k$ is the training-step index, and $\widetilde{\tau}_s$ includes the warm-up factor omitted from the main-text normalization formulas. The categorical branch uses the same linear schedule with its own warm-up length, as specified in \cref{tab:training-hyperparameters}.
Consider the offset-parameterized coordinate target
\begin{equation}
    D_{\mathrm{virt}}(a)
    \;=\; \operatorname{sg}\!\left[D_{\mathrm{ref}}-a\widetilde{\tau}_s\right],
    \qquad D_{\mathrm{ref}}=D(\vx_t,t),
    \label{eq:app-virtual-target}
\end{equation}
where $\operatorname{sg}[\cdot]$ denotes stop-gradient.
Unless the normalization factor is exactly one, $D_{\mathrm{virt}}(a)$ is not the strict Taylor approximation to $D_{s-a}$ and does not have the same $O(a^2)$ error guarantee.
It is a virtual target guided by a stabilized local direction derived from the raw JVP.
The corresponding coordinate residual is
\begin{equation}
    r_a
    = D_\theta(\vx_t,t)-D_{\mathrm{ref}}+a\widetilde{\tau}_s,
    \qquad
    \mathcal{L}_{\mathrm{cont}}(a)
    = \frac{1}{a}\,\|r_a\|_{\mathcal{M}}^2,
    \label{eq:app-offset-residual}
\end{equation}
where $\|\cdot\|_{\mathcal{M}}^2$ denotes the masked mean used for valid molecular coordinates.
The factor $1/a$ preserves the local tangent gradient as the offset changes.

The stop-gradient construction has a semi-gradient identity.
Ignoring the masking notation and writing $J_\theta D_\theta$ for the parameter Jacobian, the attached output $D_\theta$ and detached reference output $D_{\mathrm{ref}}$ have identical values at the same state, so $r_a=a\widetilde{\tau}_s$.
Consequently,
\begin{equation}
    \left.\nabla_\theta\mathcal{L}_{\mathrm{cont}}(a)\right|_{D_\theta=D_{\mathrm{ref}}}
    = 2(J_\theta D)^{\mathsf T}\widetilde{\tau}_s,
    \label{eq:app-offset-gradient}
\end{equation}
up to the chosen reduction.
Because the reference target and tangent are detached, this is a semi-gradient rather than a full gradient penalty on the tangent norm.
The offset-free coordinate objective used in the main text,
\begin{equation}
    \left\|D_\theta-\operatorname{sg}[D_{\mathrm{ref}}-\widetilde{\tau}_s]\right\|_{\mathcal M}^2,
    \label{eq:app-offset-free-coordinate}
\end{equation}
has the same semi-gradient exactly.
Thus, $a$ is redundant for the coordinate branch when the attached prediction and detached reference are evaluated at the same state, and the main formulation removes it.

\paragraph{Frozen-discrete logit tangent.}
For the categorical output collection, the categorical input $\vz_t$ is fixed during the JVP.
The path is therefore
\begin{equation}
    G_z(s;\vz_t)
    =Z^z_\theta(\vx_{t(s)},\vz_t,t(s),\gP),
    \qquad
    \tau_z=\frac{\mathrm{d}G_z(s;\vz_t)}{\mathrm{d}s}.
    \label{eq:app-frozen-categorical}
\end{equation}
This tangent describes how the categorical logits respond to the shared coordinate--time direction while the corrupted categorical context remains unchanged; it is not a derivative through a discrete jump trajectory.
For each categorical head $h\in\mathcal{H}$ and each valid entry $j\in\Omega_h$, the implementation preserves the simplex by applying the virtual displacement in logit space and then normalizing.
In particular,
\begin{align}
    q^h_{a,j}
    &= \operatorname{softmax}\!\left(\operatorname{sg}[Z^h_{\mathrm{ref},j}]
        -a\operatorname{sg}[\widetilde{\tau}_{h,j}]\right),
        \qquad j\in\Omega_h, \notag\\
    \mathcal{L}_{\mathrm{disc}}(a)
    &= \sum_{h\in\mathcal H}\rho_h\frac{1}{a|\Omega_h|}\sum_{j\in\Omega_h}
        \operatorname{KL}\!\left(
        q^h_{a,j}\,\middle\|\,\operatorname{softmax}(Z^h_{\theta,j})
    \right).
    \label{eq:app-discrete-offset}
\end{align}
We apply this construction blockwise to atom, bond, and charge logits, with valid-atom or valid-pair masks and categorical head weights $\rho_h$.
The tangent is centered over the class dimension before RMS normalization, which removes the class-constant logit direction that has no effect on the softmax.
The reference logits and tangent are detached, whereas $Z^h_\theta$ remains attached to the computation graph.
With the detached target distribution, the per-entry semi-gradient is
\begin{equation}
    \frac{\partial\mathcal{L}_{\mathrm{disc},h,j}}
    {\partial Z^h_{\theta,j}}
    =\frac{p^h_{\theta,j}-q^h_{a,j}}{a}.
    \label{eq:app-discrete-gradient}
\end{equation}

\paragraph{Local categorical geometry and tangent centering.}
\label{app:categorical-geometry}
Consider one valid entry with $K$ classes, and write $z$ for its current logits, $p=\softmax(z)$, and $v$ for its detached stabilized tangent.
For $q_a=\softmax(z-av)$, the target uses detached copies of both $z$ and $v$.
At fixed $z$ and $v$, smoothness of softmax gives
\begin{equation}
    q_a=p-aC(p)v+O(a^2),
    \qquad C(p)=\operatorname{Diag}(p)-pp^{\mathsf T}.
    \label{eq:app-softmax-expansion}
\end{equation}
The categorical score for class $y$ is $\nabla_z\log p_y=e_y-p$, so its second moment is
\begin{equation}
    \mathbb{E}_{y\sim p}[(e_y-p)(e_y-p)^{\mathsf T}]=C(p).
\end{equation}
This identifies $C(p)$ as the Fisher information matrix in logit coordinates.
If $A(z)=\log\sum_k\exp(z_k)$, then $\nabla A(z)=p$ and $\nabla^2 A(z)=C(p)$.
Consequently,
\begin{equation}
    \operatorname{KL}(q_a\|p)
    =-a q_a^{\mathsf T}v-A(z-av)+A(z)
    =\frac{a^2}{2}v^{\mathsf T}C(p)v+O(a^3).
    \label{eq:app-local-kl}
\end{equation}
This expansion describes the local value of the divergence.
During training, the target is detached, giving the logit semi-gradient
\begin{equation}
    \nabla_z\left[\frac{1}{a}\operatorname{KL}(\operatorname{sg}[q_a]\|\softmax(z))\right]
    =\frac{p-q_a}{a}=C(p)v+O(a).
    \label{eq:app-fisher-semi-gradient}
\end{equation}
Thus, differentiating the quadratic expression in \eqref{eq:app-local-kl} as a function of the shared logits would not reproduce the training update: that differentiation would also account for the target's dependence on the logits.
The update uses the Fisher matrix as a local weighting of the tangent, without applying the inverse Fisher matrix required for a natural-gradient step.

Centering removes a redundant logit direction before its scale enters the normalization.
Let $\mathbf{1}\in\mathbb{R}^K$ and $P=I-\mathbf{1}\mathbf{1}^{\mathsf T}/K$.
Softmax shift invariance implies
\begin{equation}
    C(p)\mathbf{1}=0,
    \qquad
    \softmax(z-a\tau)=\softmax(z-aP\tau).
    \label{eq:app-centering-invariance}
\end{equation}
Hence, centering alone leaves the unnormalized probability target unchanged.
However, writing $\tau=P\tau+\bar\tau\mathbf{1}$ gives
\begin{equation}
    \operatorname{RMS}(\tau)^2
    =\operatorname{RMS}(P\tau)^2+\bar\tau^2,
    \qquad \bar\tau=\frac{1}{K}\mathbf{1}^{\mathsf T}\tau.
    \label{eq:app-centering-rms}
\end{equation}
Normalizing the raw tangent would therefore let the class-constant component change the magnitude of the probability correction, even though that component has no effect on softmax.
Using $P\tau/(\operatorname{RMS}(P\tau)+c_z)$ makes the normalized direction invariant to adding any class-constant component to $\tau$.
This justifies the order of centering and normalization in \eqref{eq:logit-tangent-normalization}.

\paragraph{JVP evaluation.}
We compute one Jacobian-vector product of the network at the same $(\vx_t,t)$ state.
Its reference output supplies $D_{\mathrm{ref}}$ (and the categorical reference logits), while its tangent is taken with respect to $s=\log t$.
Since $\vx_t=\vx_0+t\mathbf{u}$ for the continuous path (with $\mathbf{u}=\boldsymbol{\epsilon}$ under VE noise),
\begin{equation}
    \tau_s
    = J_xD\,\frac{\mathrm{d}\vx_t}{\mathrm{d}s}
      + \partial_tD\,\frac{\mathrm{d}t}{\mathrm{d}s}
    = t\left(J_xD\,\mathbf{u}+\partial_tD\right),
    \qquad
    \left(\frac{\mathrm{d}\vx_t}{\mathrm{d}s},\frac{\mathrm{d}t}{\mathrm{d}s}\right)
    =(t\mathbf{u},t).
    \label{eq:app-jvp-coordinate}
\end{equation}
The primal and tangent are detached before constructing the training losses.
Consequently, this target construction requires no second noisy state, finite solver step, or solver rollout.

Holding the sampled categorical state $\vz_t$ fixed, define the conditional mean interpolant direction as
\begin{equation}
    \mathbf{v}_t(\vx;\vz_t)
    := \mathbb{E}\!\left[
        \mathbf{u}
        \mid
        \vx_t=\vx,\vz_t
    \right].
    \label{eq:app-marginal-velocity}
\end{equation}
Because the raw directional derivative is linear in $\mathbf{u}$, the corresponding conditional mean tangent is
\begin{equation}
    \mathbb{E}\!\left[
        \tau_s
        \mid
        \vx_t=\vx,\vz_t
    \right]
    =
    t\left(
        J_xD_\theta(\vx,\vz_t,t)\,
        \mathbf{v}_t(\vx;\vz_t)
        +
        \partial_tD_\theta(\vx,\vz_t,t)
    \right).
    \label{eq:app-marginal-tangent}
\end{equation}
The sampled path direction is therefore distinct from a trajectory obtained by integrating the current model: the raw single-sample JVP is a stochastic local direction whose conditional mean follows the interpolant direction associated with the fixed categorical state.

Under this log-time parameterization, the virtual time associated with a backward log-time offset is
\begin{equation}
    \tau_s=\frac{\mathrm{d}D}{\mathrm{d}\log t}
    =t\frac{\mathrm{d}D}{\mathrm{d}t},
    \qquad
    t_{\mathrm{virt}}=\exp(s-a)=t\exp(-a).
    \label{eq:app-log-time}
\end{equation}
Thus, before tangent normalization, $a$ measures a relative noise-scale change: for example, $a=0.1$ corresponds to the illustrative virtual scale factor $\exp(-0.1)\approx0.905$, independently of the absolute value of $t$.

\paragraph{Categorical offset.}
Both consistency branches use log-time parameterization, but only the categorical branch retains a finite offset magnitude.
The network is not conditioned on $a$, so $a$ defines the categorical training target without changing the inference interface $D_\theta(\vx,t)$.

\subsection{Geometric error conditioned on categorical correctness}
\label{app:conditional-diagnostic}

We examine the association between categorical prediction errors and geometric reconstruction errors at individual noisy states.
We evaluate the QM9 and GEOM-Drugs VEDA models on 10,000 distinct validation molecules each, using non-EMA weights, with self-conditioning disabled and each model's categorical noise schedule.
We evaluate 14 noise levels, $t\in\{0.03,0.04,0.055,0.075,0.1,0.14,0.2,0.3,0.45,0.65,1,1.5,2.2,3\}$.
The random seed is reset at each noise level to reuse the sampled priors across evaluations.

For atom-type and charge predictions, the geometric error of atom $i$ is $e_i=\|\widehat{\vx}_i-\vx_{0,i}\|_2$, measured in \AA{}.
For a bond prediction on pair $(i,j)$, it is the absolute distance error
\begin{equation}
    e_{ij}=\left|\|\widehat{\vx}_i-\widehat{\vx}_j\|_2-\|\vx_{0,i}-\vx_{0,j}\|_2\right|.
\end{equation}
Predicted categorical classes are obtained by argmax and compared with the clean labels.
The true-bond analysis includes only unique pairs $i<j$ with a nonzero clean bond class, excluding nonbonded pairs.
For each categorical head $h$, with predicted class $\widehat{y}$ and clean class $y_0$, we compute
\begin{equation}
    \Delta_h(t)
    =\mathbb{E}[e\mid\widehat{y}\ne y_0,t]
    -\mathbb{E}[e\mid\widehat{y}=y_0,t].
    \label{eq:conditional-geometry-gap}
\end{equation}
The empirical means pool valid entries within each correctness group.
We estimate percentile 95\% confidence intervals using 1,000 paired molecule-level bootstrap replicates, resampling whole molecules and recomputing both group means with the same resampled molecules.
This preserves dependence among atoms and bonds within each molecule.

\begin{figure}[ht]
\centering
\includegraphics[width=\linewidth]{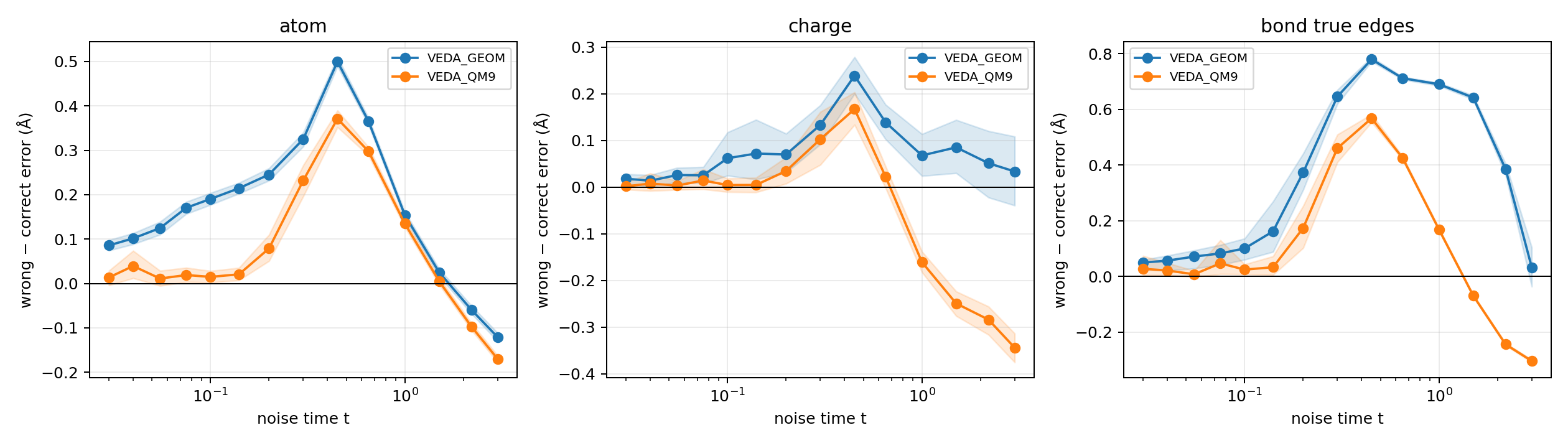}
\caption{Geometric error conditioned on categorical correctness for VEDA on QM9 and GEOM-Drugs.
The panels show the wrong-minus-correct error gap for atom types, charges, and true bonds over the full noise grid; shaded bands denote paired molecule-bootstrap 95\% confidence intervals.
Positive values indicate larger geometric errors among incorrectly classified entries.
Each curve is a within-model diagnostic; absolute gap magnitudes do not rank model quality across the two datasets.}
\label{fig:conditional-geometry-gap}
\end{figure}

\begin{table}[ht]
\centering
\caption{Geometric error gaps conditioned on categorical correctness on QM9.
Positive $\Delta$ indicates greater geometric error for incorrectly predicted categories.
All values and molecule-bootstrap 95\% confidence intervals are in \AA{}.}
\label{tab:conditional-geometry-gap}
\small
\begin{tabular}{ccccc}
\toprule
& \multicolumn{2}{c}{Atom type} & \multicolumn{2}{c}{True bond} \\
$t$ & $\Delta$ & 95\% CI & $\Delta$ & 95\% CI \\
\midrule
0.20 & 0.079 & [0.051, 0.110] & 0.173 & [0.102, 0.253] \\
0.30 & 0.232 & [0.196, 0.267] & 0.461 & [0.410, 0.510] \\
0.45 & 0.371 & [0.352, 0.390] & 0.568 & [0.554, 0.583] \\
0.65 & 0.298 & [0.288, 0.307] & 0.425 & [0.419, 0.432] \\
1.00 & 0.135 & [0.127, 0.143] & 0.168 & [0.164, 0.173] \\
\bottomrule
\end{tabular}
\end{table}

Both datasets show a positive intermediate-noise association between atom-type errors and coordinate errors (\cref{fig:conditional-geometry-gap}).
At $t=0.45$, the atom gap is $0.371$~\AA{} (95\% CI $[0.352,0.390]$) on QM9 and $0.500$~\AA{} ($[0.490,0.510]$) on GEOM-Drugs.
The corresponding true-bond gaps are $0.568$~\AA{} ($[0.554,0.583]$) and $0.780$~\AA{} ($[0.772,0.788]$).
\Cref{tab:conditional-geometry-gap} gives additional QM9 values.

The atom gap approaches zero near $t=1.5$ and becomes negative by $t=2.2$ in both datasets.
The true-bond association persists to higher noise levels on GEOM-Drugs: at $t=1.5$, its gap remains $0.642$~\AA{} ($[0.635,0.650]$), whereas the QM9 gap is $-0.070$~\AA{}.
The GEOM-Drugs true-bond gap approaches zero only around $t=3$.
Charge also differs between datasets: the QM9 gap changes sign above approximately $t=0.65$, while the GEOM-Drugs estimate remains weakly positive through most of the grid, with intervals including zero at $t=2.2$ and $t=3$.
Rare incorrect predictions at low noise levels produce wider intervals, particularly on QM9.

These within-model diagnostics support joint supervision of geometry and categorical predictions, with the associated noise range depending on the modality and dataset.
They measure association rather than a causal effect of categorical errors or tangent consistency.

\clearpage
\subsection{Certainty regularization}
\label{app:certainty}

The certainty regularizer used in our experiments follows the correctness--certainty separation in dParallel~\citep{chen2026dparallel}.
For a valid categorical entry $j\in\Omega_h$ of head $h\in\mathcal H$, let $y_{h,j}$ be the clean class and $p^h_j=\softmax(Z^h_{\theta,j})$ be the ordinary forward-pass prediction.
We define a correctness gate and predictive entropy as
\begin{equation}
    g_{h,j}=\mathbf{1}\!\left[\argmax_v p^h_{jv}=y_{h,j}\right],
    \qquad
    H_{h,j}=-\sum_v p^h_{jv}\log p^h_{jv}.
    \label{eq:app-certainty-gate}
\end{equation}
The auxiliary loss is
\begin{equation}
    \mathcal{L}_{\mathrm{cert}}
    =\sum_{h\in\mathcal H}\operatorname{Reduce}_{j\in\Omega_h}\!\left(\operatorname{sg}[g_{h,j}]H_{h,j}\right),
    \label{eq:app-certainty-loss}
\end{equation}
where the configured valid-entry reduction is applied separately to the atom, bond, and charge heads before aggregation.
Padding entries are excluded, and the native softmax temperature is used.
This term encourages confidence only for correct predictions. The training loss used in the reported experiments is
\begin{equation}
    \mathcal{L}_{\mathrm{train}}
    = \mathcal{L}_{\mathrm{TangentMol}}
    + \lambda_{\mathrm{cert}}\mathcal{L}_{\mathrm{cert}},
    \label{eq:training-objective}
\end{equation}
with the dataset-specific weight given in \cref{tab:training-hyperparameters}.
It uses clean molecular labels and same-state logits and does not participate in the JVP target construction.

\subsection{QM9 and GEOM-Drugs numerical results}
\label{app:qm9-geom-tables}

Tables~\ref{tab:main-results} and~\ref{tab:geom-results} report the full numerical results summarized by the quality--efficiency curves in \cref{fig:low-nfe-curves}.
Rows marked $^\dagger$ are literature-reported operating points from FlashMol~\citep{wei2026flashmol}, EDM~\citep{hoogeboom2022equivariant}, and GeoLDM~\citep{xu2023geometric}.
For these external baselines, we only populate NFE, validity, and molecule stability when reported; a dash denotes an unavailable metric.
Their original evaluation protocols are retained and are not recomputed with the evaluator used for the other rows.

\paragraph{Comparison with FlashMol.}
We do not place FlashMol~\citep{wei2026flashmol} in the matched-budget comparison of \cref{tab:main-lownfe} because its reported numbers come from a different model family, training pipeline, and evaluation protocol.
We checked each point below against the FlashMol paper and its released code.\footnote{\url{https://github.com/MuLabPKU/FlashMol}}

\emph{Model and training pipeline.}
FlashMol distills a pretrained GeoLDM teacher~\citep{xu2023geometric}, a latent-space variant of EDM~\citep{hoogeboom2022equivariant} trained with variance-preserving $\epsilon$-prediction and a polynomial noise schedule (\texttt{polynomial\_2}).
The student is initialized from the teacher and trained jointly with a fake-score network and a discriminator, using distribution-matching, adversarial, and Jensen--Shannon losses.
Its step counts therefore describe a distilled sampler that depends on a separately pretrained multi-step model.
TangentMol instead trains a single network from scratch in one stage and samples with the unchanged base sampler.

\emph{Bond-implicit generation.}
Like EDM and GeoLDM, FlashMol generates atom types and coordinates only.
Bonds are not predicted but inferred after sampling from pairwise distances with a lookup table (\texttt{get\_bond\_order} in \texttt{qm9/bond\_analyze.py}).
Its molecule stability therefore checks whether interatomic distances fall into the lookup windows that yield correct valences.
TangentMol and the other rows evaluated with our pipeline predict bond types and formal charges directly, and their stability and validity are computed on the predicted molecular graph.
The two stability numbers measure different quantities and are not directly comparable.

\emph{Validity definition.}
The released FlashMol evaluation code, inherited unchanged from EDM and GeoLDM, defines validity more permissively than our connected validity.
It converts each molecule to SMILES after keeping only its largest fragment (\texttt{qm9/rdkit\_functions.py}), so disconnected molecules can still count as valid.
On GEOM-Drugs, it also restricts every inferred bond to a single bond before RDKit sanitization (\texttt{limit\_bonds\_to\_one=True}), and RDKit fills any remaining valence with implicit hydrogens.
Under this definition, a molecule fails only if some atom exceeds its maximum valence.
This is consistent with the reported GEOM-Drugs validity of FlashMol staying above 99.6\% at 4, 5, and 8 steps, while molecule stability is not reported for that dataset.
The EDM and GeoLDM rows marked $^\dagger$ follow the same protocol.

\emph{Reported metrics.}
FlashMol reports atom stability, molecule stability, validity, and valid-and-unique rate, but not connected validity, FCD, energy, or strain.
The metrics on which we base our main claims are therefore unavailable for it.
FlashMol itself leaves bond-explicit generators such as SemlaFlow out of its comparison for the same reason, arguing that directly generated bonds make stability and validity easy to saturate.
We therefore list its reported values only as literature operating points and do not compare them with the values computed by our evaluator.
A controlled comparison would require a bond-explicit FlashMol student distilled from the same base model and evaluated with our pipeline, which we leave to future work.

\begin{table}[t]
\centering
\caption{QM9 generation results.
The SemlaFlow and VEDA blocks provide reference operating points, followed by the TangentMol results.
The MiDi, FlowMol2, EQGAT-diff, and SemlaFlow rows are computed with the same evaluator and metric definitions as the TangentMol rows; a dash denotes an unavailable metric.
TangentMol entries report means $\pm$ standard deviations across three independent training runs with different random seeds; standard deviations for percentage-valued metrics are in percentage points.
Connected validity requires a valid molecular graph to form a single connected component.
Optimized RMSD is computed on valid molecules, so its evaluated subset varies with connected validity across sampling budgets.
Rows marked $^\dagger$ are literature-reported and use the EDM validity definition (distance-inferred bonds, largest fragment only), so their Valid column is not comparable to the other rows.}
\label{tab:main-results}
\small
\newcommand{\seedstat}[2]{%
  \begingroup
  \renewcommand{\arraystretch}{0.75}%
  \begin{tabular}[t]{@{}c@{}}#1\\[-1pt]{\scriptsize$\pm$#2}\end{tabular}%
  \endgroup}
\resizebox{\linewidth}{!}{%
\begin{tabular}{lcccccccc}
\toprule
Method & $\mathrm{NFE}$ & \shortstack{Connected\\validity $\uparrow$} & \shortstack{Valid\\$\uparrow$} & \shortstack{Mol.~\\stability $\uparrow$} & \shortstack{FCD\\$\downarrow$} & \shortstack{Opt.~RMSD\\$\downarrow$} & \shortstack{Energy\\$\downarrow$} & \shortstack{Strain\\$\downarrow$} \\
\midrule
FlashMol$^\dagger$ & 8    & \dashcell & 96.97 & 94.87 & \dashcell & \dashcell & \dashcell & \dashcell \\
FlashMol$^\dagger$ & 5    & \dashcell & 92.67& 87.05 & \dashcell & \dashcell & \dashcell & \dashcell \\
FlashMol$^\dagger$ & 4    & \dashcell & 90.70 & 83.89 & \dashcell & \dashcell & \dashcell & \dashcell \\
EDM$^\dagger$      & 1000 & \dashcell & 91.9 & 82.0 & \dashcell & \dashcell & \dashcell & \dashcell \\
GeoLDM$^\dagger$   & 1000 & \dashcell & 93.8 & 89.4 & \dashcell & \dashcell & \dashcell & \dashcell \\
\midrule
MiDi       & 200  & 86.9 & 88.8 & 82.2 & 1.01 & 0.331 & 41.63 & 19.64 \\
MiDi       & 500  & 98.0 & 98.0 & 97.6 & 0.96 & 0.309 & 34.38 & 12.04 \\
FlowMol2   & 4    & 14.0 & 29.2 & 7.8  & 3.40 & 0.367 & 312.63 & 297.64 \\
FlowMol2   & 8    & 72.8 & 78.9 & 68.3 & 1.74 & 0.413 & 67.54  & 44.10 \\
FlowMol2   & 16   & 94.0 & 95.0 & 90.2 & 1.45 & 0.324 & 41.35  & 15.30 \\
FlowMol2   & 30   & 97.4 & 97.7 & 92.9 & 1.38 & 0.279 & 38.12  & 11.25 \\
FlowMol2   & 50   & 98.2 & 98.4 & 92.8 & 1.36 & 0.268 & 36.91  & 10.41 \\
FlowMol2   & 100  & 98.6 & 98.7 & 93.3 & 1.41 & 0.262 & 36.62  & 10.00 \\
EQGAT-diff & 50   & 88.8 & 90.1 & 85.6 & 5.00 & 0.222 & 56.75  & 18.47 \\
EQGAT-diff & 100  & 96.4 & 96.7 & 95.4 & 5.09 & 0.197 & 51.18  & 12.62 \\
EQGAT-diff & 200  & 98.8 & 98.8 & 98.5 & 4.80 & 0.185 & 47.59  & 11.04 \\
EQGAT-diff & 500  & 99.1 & 99.1 & 98.9 & 2.80 & 0.345 & 39.56  & 18.00 \\
\midrule
SemlaFlow & 100 & 99.5 & 99.5 & 99.6 & 1.50 & 0.231 & 39.38 & 14.70 \\
SemlaFlow & 50  & 99.7 & 99.7 & 99.7 & 1.64 & 0.224 & 39.47 & 14.99 \\
SemlaFlow & 30  & 98.6 & 98.6 & 99.4 & 1.80 & 0.220 & 41.95 & 15.23 \\
SemlaFlow & 20  & 98.5 & 98.5 & 99.3 & 1.83 & 0.225 & 44.55 & 16.15 \\
SemlaFlow & 10  & 96.8 & 97.1 & 96.8 & 2.02 & 0.249 & 48.63 & 23.50 \\
VEDA & 100 & 99.9 & 99.9 & 99.9 & 1.60 & 0.209 & 28.44  & 8.58 \\
VEDA & 50  & 99.7 & 99.7 & 99.8 & 1.48 & 0.227 & 31.08  & 9.63 \\
VEDA & 30  & 98.7 & 98.7 & 98.8 & 1.50 & 0.253 & 35.08  & 11.46 \\
VEDA & 16  & 88.7 & 90.5 & 87.2 & 1.77 & 0.348 & 65.89  & 40.51 \\
VEDA & 8   & 43.9 & 56.8 & 36.9 & 2.98 & 0.444 & 261.38 & 235.42 \\
VEDA & 4   & 7.8  & 29.8 & 4.6  & 7.55 & 0.260 & 987.58 & 969.70 \\
\midrule
TangentMol & 16 & \seedstat{96.17}{0.25} & \seedstat{96.27}{0.25} & \seedstat{96.57}{0.15} & \seedstat{1.58}{0.17} & \seedstat{0.3660}{0.0101} & \seedstat{26.58}{0.79} & \seedstat{12.22}{0.26} \\
TangentMol & 8  & \seedstat{93.33}{0.31} & \seedstat{93.73}{0.31} & \seedstat{94.13}{0.32} & \seedstat{0.99}{0.02} & \seedstat{0.3463}{0.0045} & \seedstat{38.09}{0.65} & \seedstat{17.67}{0.09} \\
TangentMol & 4  & \seedstat{79.30}{1.25} & \seedstat{82.40}{1.39} & \seedstat{78.13}{1.32} & \seedstat{1.41}{0.05} & \seedstat{0.3787}{0.0081} & \seedstat{78.11}{0.71} & \seedstat{52.86}{0.83} \\
TangentMol & 3  & \seedstat{64.17}{0.90} & \seedstat{70.97}{0.86} & \seedstat{61.40}{0.78} & \seedstat{1.57}{0.05} & \seedstat{0.4147}{0.0091} & \seedstat{131.43}{5.40} & \seedstat{107.60}{5.53} \\
TangentMol & 2  & \seedstat{30.80}{1.08} & \seedstat{46.40}{0.20} & \seedstat{26.43}{0.97} & \seedstat{2.57}{0.22} & \seedstat{0.4210}{0.0090} & \seedstat{347.56}{13.48} & \seedstat{327.14}{14.06} \\
\bottomrule
\end{tabular}}
\end{table}

\begin{table}[t]
\centering
\caption{GEOM-Drugs results.
The MiDi results follow the Semla-style comparison in the VEDA paper, and all other rows without $^\dagger$ are reported using the same evaluator and metric implementation.
Rows marked $^\dagger$ are literature-reported and use the EDM validity definition, which keeps only the largest fragment and treats every distance-inferred bond as a single bond, so their Valid column is not comparable to the other rows.
Lower is better for optimized RMSD, energy, strain, and FCD; percentages are higher-is-better.
Optimized RMSD is computed on valid molecules, so its evaluated subset varies with connected validity across sampling budgets.
A dash denotes a metric unavailable for that method.}
\label{tab:geom-results}
\small
\resizebox{\linewidth}{!}{%
\begin{tabular}{lcccccccc}
\toprule
Method & $\mathrm{NFE}$ & \shortstack{Connected\\validity $\uparrow$} & \shortstack{Valid\\$\uparrow$} & \shortstack{Mol.~\\stability $\uparrow$} & \shortstack{FCD\\$\downarrow$} & \shortstack{Opt.~RMSD\\$\downarrow$} & \shortstack{Energy\\$\downarrow$} & \shortstack{Strain\\$\downarrow$} \\
\midrule
FlashMol$^\dagger$ & 8    & \dashcell & 99.86 & \dashcell & \dashcell & \dashcell & \dashcell & \dashcell \\
FlashMol$^\dagger$ & 5    & \dashcell & 99.69 & \dashcell & \dashcell & \dashcell & \dashcell & \dashcell \\
FlashMol$^\dagger$ & 4    & \dashcell & 99.72 & \dashcell & \dashcell & \dashcell & \dashcell & \dashcell \\
EDM$^\dagger$      & 1000 & \dashcell & 92.6  & \dashcell & \dashcell & \dashcell & \dashcell & \dashcell \\
GeoLDM$^\dagger$   & 1000 & \dashcell & 99.3  & \dashcell & \dashcell & \dashcell & \dashcell & \dashcell \\
\midrule
MiDi    & 200 & 46.2 & 54.5 & 25.4 & 9.02 & 1.123 & 100.48 & 65.91 \\
MiDi    & 500 & 70.6 & 77.9 & 40.5 & 6.43 & 1.217 & 90.91  & 46.64 \\
EQGAT-diff & 50  & 32.1 & 35.3 & 30.5 & \dashcell & 0.679 & 153.56 & 95.07 \\
EQGAT-diff & 100 & 39.8 & 42.1 & 39.7 & \dashcell & 0.704 & 132.13 & 64.76 \\
EQGAT-diff & 200 & 39.0 & 40.4 & 40.2 & \dashcell & 0.460 & 120.04 & 48.55 \\
EQGAT-diff & 300 & 84.3 & 86.1 & 85.4 & 19.44 & 0.822 & 90.04  & 32.09 \\
EQGAT-diff & 500 & 90.1 & 93.5 & 93.0 & 6.20 & 1.096 & 68.51  & 29.35 \\
FlowMol2 & 4   & 0.0  & 0.5  & 0.0  & 58.87 & 0.000 & \dashcell & \dashcell \\
FlowMol2 & 8   & 2.6  & 12.2 & 3.5  & 44.09 & 0.699 & 270.13 & 290.00 \\
FlowMol2 & 16  & 31.3 & 54.2 & 33.4 & 29.31 & 1.197 & 150.97 & 137.14 \\
FlowMol2 & 30  & 49.1 & 67.4 & 44.9 & 20.61 & 1.217 & 95.34  & 78.38 \\
FlowMol2 & 50  & 64.7 & 81.8 & 55.0 & 16.26 & 1.230 & 86.61  & 60.42 \\
FlowMol2 & 100 & 70.7 & 86.8 & 58.9 & 13.95 & 1.230 & 80.60  & 48.42 \\
FlowMol2 & 250 & 72.9 & 89.6 & 58.8 & 12.70 & 1.230 & 74.76  & 42.56 \\
FlowMol3 & 8   & 9.7  & 24.2 & 9.3  & 39.91 & 0.617 & 778.85 & 742.34 \\
FlowMol3 & 16  & 56.3 & 65.5 & 55.7 & 27.17 & 0.935 & 280.03 & 244.08 \\
FlowMol3 & 30  & 84.2 & 89.9 & 88.1 & 14.87 & 0.922 & 95.28  & 71.39 \\
FlowMol3 & 50  & 96.7 & 99.0 & 98.8 & 9.86  & 0.847 & 57.03  & 34.37 \\
FlowMol3 & 100 & 98.7 & 99.9 & 99.9 & 7.43  & 0.804 & 42.00  & 19.71 \\
FlowMol3 & 250 & 99.7 & 99.9 & 99.8 & 5.75  & 0.824 & 39.49  & 16.29 \\
SemlaFlow & 100 & 92.0 & 95.0 & 98.1 & 6.06 & 0.844 & 104.07 & 65.06 \\
VEDA    & 100 & 96.8 & 98.5 & 97.8 & 28.40 & 0.550 & 41.70  & 12.60 \\
VEDA    & 50  & 92.3 & 96.8 & 95.2 & 28.60 & 0.650 & 52.90  & 17.30 \\
VEDA    & 30  & 79.4 & 87.2 & 79.5 & 30.80 & 0.740 & 88.50  & 48.50 \\
VEDA    & 16  & 31.7 & 51.6 & 26.5 & 36.60 & 0.740 & 312.90 & 265.20 \\
VEDA    & 8   & 3.9  & 16.0 & 2.5  & \dashcell & 0.400 & 729.40 & 687.90 \\
VEDA    & 4   & 0.0  & 27.5 & 0.1  & \dashcell & 0.000 & \dashcell & \dashcell \\
\midrule
TangentMol & 100 & 95.4 & 96.5 & 98.0 & 6.70  & 0.720 & 52.20  & 15.00 \\
TangentMol & 50  & 94.6 & 96.2 & 98.2 & 7.50  & 0.820 & 55.90  & 17.30 \\
TangentMol & 30  & 91.9 & 94.3 & 97.4 & 8.30  & 0.950 & 58.90  & 21.90 \\
TangentMol & 16  & 85.4 & 89.8 & 92.1 & 13.50 & 1.000 & 70.10  & 32.90 \\
TangentMol & 8   & 64.4 & 71.5 & 67.3 & 21.70 & 1.070 & 125.50 & 84.10 \\
TangentMol & 4   & 13.2 & 20.6 & 11.8 & \dashcell & 0.650 & 445.40 & 391.40 \\
\bottomrule
\end{tabular}}
\end{table}

\subsection{Full ablation results}
\label{app:ablation-full}

\Cref{tab:qm9-ablation-full,tab:geom-ablation-full} extend the ablation in \cref{tab:ablation}.
\Cref{tab:qm9-ablation-full} lists the intermediate QM9 configuration steps from VEDA to VEDA-FS together with energy at 4, 8, 16, and 100 steps.
On QM9, the tangent terms give the largest few-step gains, and certainty regularization mainly acts at larger budgets: without it, molecule stability of VEDA-FS + both tangent terms falls from 95.5\% at 16 steps to 94.1\% at 100 steps, whereas the full model reaches 98.2\%.
\Cref{tab:geom-ablation-full} reports the GEOM-Drugs objective ablation at all sampling budgets; all its rows share the VEDA-FS training configuration, sampler, and evaluator used for \cref{tab:geom-results}.
On GEOM-Drugs, the coordinate tangent gives the largest FCD reduction at every budget where FCD is reported.
From 16 steps on, certainty regularization slightly raises FCD (12.20 to 13.50 at 16 steps) but raises connected validity from 76.8\% to 85.4\% and molecule stability from 84.5\% to 92.1\%.
At 30 steps and above, VEDA-FS has higher validity and lower energy and strain than TangentMol, while TangentMol retains lower FCD (6.70 versus 16.00 at 100 steps).
%
The tangent terms and certainty regularization improve validity and stability most clearly at 4 and 8 steps. From 30 steps on, VEDA-FS attains slightly higher validity and lower energy and strain.

\begin{table}[t]
\centering
\caption{Full training-configuration and objective ablation on QM9 at 4, 8, 16, and 100 NFE.
The + Muon, + remove coordinate preconditioning, and VEDA-FS blocks cumulatively introduce Muon, remove coordinate preconditioning, and remove self-conditioning; all rows from VEDA-FS onward share the resulting configuration, and all rows share one sampler and evaluator.
TangentMol entries are means over three training runs.
The added coordinate-tangent + certainty and logit-tangent + certainty blocks complete all eight combinations of the coordinate tangent, logit tangent, and certainty objectives on VEDA-FS. Each new block uses one training run and 10,000 generated molecules per budget.
The VEDA rows use different sampling settings from \cref{fig:low-nfe-curves,tab:main-results} and are not directly comparable to them.}
\label{tab:qm9-ablation-full}
\small
\resizebox{\linewidth}{!}{%
\begin{tabular}{lcccccc}
\toprule
Configuration / objective & $\mathrm{NFE}$ & \shortstack{Connected\\validity $\uparrow$} & \shortstack{Mol.\\stability $\uparrow$} & FCD $\downarrow$ & Energy $\downarrow$ & Strain $\downarrow$ \\
\midrule
VEDA & 4   & 2.9  & 1.4  & 10.52 & 5550.00 & 5540.85 \\
VEDA & 8   & 68.7 & 61.7 & 5.22  & 174.20  & 136.45 \\
VEDA & 16  & 96.3 & 95.9 & 3.17  & 51.76   & 15.89 \\
VEDA & 100 & 99.6 & 99.8 & 1.43  & 35.35   & 9.62 \\
\midrule
+ Muon & 4   & 3.2  & 2.8  & 17.97 & 2604.10 & 2594.19 \\
+ Muon & 8   & 74.2 & 71.1 & 5.16  & 260.18  & 222.98 \\
+ Muon & 16  & 97.9 & 97.4 & 3.35  & 50.68   & 15.74 \\
+ Muon & 100 & 99.7 & 99.8 & 1.82  & 35.12   & 9.81 \\
\midrule
+ remove coordinate preconditioning & 4   & 34.6 & 29.9 & 7.11 & 282.92 & 248.67 \\
+ remove coordinate preconditioning & 8   & 88.0 & 86.2 & 4.89 & 63.42  & 26.57 \\
+ remove coordinate preconditioning & 16  & 98.2 & 98.0 & 3.34 & 45.70  & 11.30 \\
+ remove coordinate preconditioning & 100 & 99.8 & 99.8 & 1.79 & 33.86  & 9.02 \\
\midrule
+ remove self-conditioning (VEDA-FS) & 4   & 53.3 & 49.1 & 6.54 & 165.03 & 128.30 \\
+ remove self-conditioning (VEDA-FS) & 8   & 92.7 & 91.6 & 4.15 & 55.69  & 19.61 \\
+ remove self-conditioning (VEDA-FS) & 16  & 98.9 & 98.7 & 2.91 & 44.35  & 11.09 \\
+ remove self-conditioning (VEDA-FS) & 100 & 99.7 & 99.7 & 1.60 & 33.90  & 9.21 \\
\midrule
VEDA-FS + certainty & 4   & 66.5 & 62.0 & 5.96 & 147.32 & 109.68 \\
VEDA-FS + certainty & 8   & 94.4 & 93.4 & 4.08 & 52.65  & 18.09 \\
VEDA-FS + certainty & 16  & 99.2 & 99.1 & 2.99 & 43.27  & 11.10 \\
VEDA-FS + certainty & 100 & 99.8 & 99.8 & 1.95 & 32.52  & 9.10 \\
\midrule
VEDA-FS + coordinate tangent & 4   & 74.8 & 73.6 & 1.38 & 80.11 & 56.25 \\
VEDA-FS + coordinate tangent & 8   & 92.0 & 93.1 & 1.07 & 39.23 & 19.74 \\
VEDA-FS + coordinate tangent & 16  & 95.6 & 96.5 & 1.51 & 27.54 & 13.45 \\
VEDA-FS + coordinate tangent & 100 & 98.8 & 98.6 & 1.89 & 24.49 & 10.02 \\
\midrule
VEDA-FS + logit tangent & 4   & 63.8 & 59.4 & 4.36 & 151.58 & 115.91 \\
VEDA-FS + logit tangent & 8   & 94.4 & 93.7 & 3.90 & 55.33  & 18.67 \\
VEDA-FS + logit tangent & 16  & 99.0 & 99.1 & 2.85 & 44.12  & 11.13 \\
VEDA-FS + logit tangent & 100 & 99.6 & 99.8 & 1.62 & 35.09  & 9.27 \\
\midrule
VEDA-FS + coordinate tangent + certainty & 4 & 77.62 & 76.39 & 1.38 & 81.26 & 56.00 \\
VEDA-FS + coordinate tangent + certainty & 8 & 93.03 & 94.21 & 1.03 & 37.58 & 17.78 \\
VEDA-FS + coordinate tangent + certainty & 16 & 96.10 & 96.76 & 1.60 & 25.65 & 12.13 \\
VEDA-FS + coordinate tangent + certainty & 100 & 99.03 & 98.72 & 2.19 & 23.45 & 8.88 \\
\midrule
VEDA-FS + logit tangent + certainty & 4 & 64.04 & 60.68 & 5.02 & 135.34 & 98.94 \\
VEDA-FS + logit tangent + certainty & 8 & 93.75 & 92.97 & 4.13 & 54.24 & 18.80 \\
VEDA-FS + logit tangent + certainty & 16 & 98.82 & 98.53 & 3.05 & 43.89 & 11.59 \\
VEDA-FS + logit tangent + certainty & 100 & 99.75 & 99.81 & 1.85 & 34.46 & 9.38 \\
\midrule
VEDA-FS + both tangent terms & 4   & 78.3 & 77.9 & 1.38 & 78.69 & 53.80 \\
VEDA-FS + both tangent terms & 8   & 92.8 & 94.2 & 1.00 & 38.82 & 18.78 \\
VEDA-FS + both tangent terms & 16  & 95.7 & 95.5 & 1.49 & 30.73 & 15.23 \\
VEDA-FS + both tangent terms & 100 & 97.2 & 94.1 & 2.00 & 32.06 & 16.38 \\
\midrule
TangentMol & 4   & 79.3 & 78.1 & 1.41 & 78.11 & 52.86 \\
TangentMol & 8   & 93.3 & 94.1 & 0.99 & 38.09 & 17.67 \\
TangentMol & 16  & 96.1 & 96.5 & 1.57 & 26.58 & 12.22 \\
TangentMol & 100 & 98.8 & 98.2 & 2.30 & 23.78 & 9.61 \\
\bottomrule
\end{tabular}}
\end{table}

\begin{table}[t]
\centering
\caption{Full GEOM-Drugs objective ablation.
VEDA-FS + $\vx$ adds the coordinate tangent, VEDA-FS + $\vx,\vz$ adds both tangent terms, and TangentMol further adds certainty regularization.
Lower is better for optimized RMSD, energy, strain, and FCD; percentages are higher-is-better.
FCD is not reported at 4 steps.
Uniqueness rounds to 100\% and novelty is at least 99.1\% in every setting.}
\label{tab:geom-ablation-full}
\small
\resizebox{\linewidth}{!}{%
\begin{tabular}{lcccccccc}
\toprule
Objective & $\mathrm{NFE}$ & \shortstack{Connected\\validity $\uparrow$} & \shortstack{Valid\\$\uparrow$} & \shortstack{Mol.~\\stability $\uparrow$} & \shortstack{FCD\\$\downarrow$} & \shortstack{Opt.~RMSD\\$\downarrow$} & \shortstack{Energy\\$\downarrow$} & \shortstack{Strain\\$\downarrow$} \\
\midrule
VEDA-FS & 4   & 2.9  & 7.9  & 2.2  & \dashcell & 0.410 & 481.70 & 447.50 \\
VEDA-FS & 8   & 46.5 & 48.7 & 45.3 & 39.40 & 0.750 & 180.40 & 113.60 \\
VEDA-FS & 16  & 85.6 & 88.8 & 87.2 & 28.60 & 0.840 & 89.70  & 39.10 \\
VEDA-FS & 30  & 92.4 & 96.5 & 97.4 & 20.30 & 0.880 & 57.90  & 20.30 \\
VEDA-FS & 50  & 95.9 & 98.4 & 99.1 & 17.10 & 0.830 & 51.80  & 17.20 \\
VEDA-FS & 100 & 97.1 & 99.4 & 99.7 & 16.00 & 0.720 & 36.60  & 13.40 \\
\midrule
VEDA-FS + $\vx$ & 4   & 7.9  & 14.3 & 4.5  & \dashcell & 0.690 & 552.20 & 509.10 \\
VEDA-FS + $\vx$ & 8   & 47.6 & 56.6 & 47.2 & 26.50 & 1.020 & 158.00 & 123.10 \\
VEDA-FS + $\vx$ & 16  & 81.5 & 84.7 & 86.0 & 14.50 & 0.990 & 68.10  & 33.70 \\
VEDA-FS + $\vx$ & 30  & 90.2 & 92.6 & 95.9 & 9.50  & 0.900 & 58.20  & 23.10 \\
VEDA-FS + $\vx$ & 50  & 92.0 & 92.8 & 97.2 & 8.00  & 0.780 & 50.60  & 16.50 \\
VEDA-FS + $\vx$ & 100 & 95.3 & 96.6 & 98.0 & 8.00  & 0.680 & 45.10  & 14.50 \\
\midrule
VEDA-FS + $\vx,\vz$ & 4   & 10.4 & 20.0 & 8.0  & \dashcell & 0.600 & 460.20 & 408.10 \\
VEDA-FS + $\vx,\vz$ & 8   & 52.8 & 57.8 & 54.3 & 25.80 & 1.030 & 139.40 & 100.40 \\
VEDA-FS + $\vx,\vz$ & 16  & 76.8 & 79.8 & 84.5 & 12.20 & 1.020 & 71.30  & 35.10 \\
VEDA-FS + $\vx,\vz$ & 30  & 81.9 & 83.7 & 90.8 & 7.30  & 0.930 & 59.50  & 22.70 \\
VEDA-FS + $\vx,\vz$ & 50  & 83.4 & 84.7 & 92.8 & 6.80  & 0.820 & 50.90  & 18.00 \\
VEDA-FS + $\vx,\vz$ & 100 & 88.6 & 89.0 & 93.1 & 6.40  & 0.720 & 52.20  & 15.90 \\
\midrule
TangentMol & 4   & 13.2 & 20.6 & 11.8 & \dashcell & 0.650 & 445.40 & 391.40 \\
TangentMol & 8   & 64.4 & 71.5 & 67.3 & 21.70 & 1.070 & 125.50 & 84.10 \\
TangentMol & 16  & 85.4 & 89.8 & 92.1 & 13.50 & 1.000 & 70.10  & 32.90 \\
TangentMol & 30  & 91.9 & 94.3 & 97.4 & 8.30  & 0.950 & 58.90  & 21.90 \\
TangentMol & 50  & 94.6 & 96.2 & 98.2 & 7.50  & 0.820 & 55.90  & 17.30 \\
TangentMol & 100 & 95.4 & 96.5 & 98.0 & 6.70  & 0.720 & 52.20  & 15.00 \\
\bottomrule
\end{tabular}}
\end{table}

\subsection{Compute-matched VEDA-FS and tangent normalization}
\label{app:extra-ablations}

\Cref{tab:qm9-extra-ablation} reports two additional QM9 controls, evaluated with the sampler and evaluator of \cref{tab:qm9-ablation-full}.
The compute-matched VEDA-FS continues the 300-epoch VEDA-FS run to 520 epochs with the same constant learning rate, which is $1.73\times$ the original training epochs and exceeds the $1.71\times$ training-time overhead of TangentMol (\cref{sec:setup}).
The additional training changes VEDA-FS only slightly: at 4 steps, connected validity rises from 53.3\% to 57.2\% and FCD falls from 6.54 to 6.08, compared with 79.3\% and 1.41 for TangentMol.
The few-step gains of TangentMol therefore do not come from its additional training compute.

The two no-normalization variants remove the RMS normalization of the coordinate and categorical tangents (\cref{eq:coordinate-tangent-normalization,eq:logit-tangent-normalization}) and keep every other TangentMol setting.
Without normalization, the raw tangent scale also changes the average target displacement, making it smaller for coordinates and larger for categorical logits.
The rescaled variant corrects this by rescaling the raw coordinate tangent and the categorical offset $a$ so that the average target displacement of each branch matches the default setting, calibrated on the tangent RMS of a trained TangentMol model.
Both variants improve over VEDA-FS at 4 steps but fall short of TangentMol: connected validity is 73.5\% and 69.9\%, FCD is 2.93 and 2.90, and strain is 79.01 and 99.46, compared with 79.3\%, 1.41, and 52.86.
Because matching the average scale does not recover the default results, the benefit comes from normalizing each molecule's tangent rather than from the overall target magnitude.
At 16 steps, both variants reach lower FCD than TangentMol (1.11 and 1.24 versus 1.57) but lower connected validity (94.7\% and 92.7\% versus 96.1\%).

\begin{table}[t]
\centering
\caption{Compute-matched VEDA-FS and tangent-normalization ablation on QM9 at 4, 8, 16, and 100 NFE.
VEDA-FS (520 epochs) continues the 300-epoch VEDA-FS run.
The no-normalization rows remove the RMS normalization of both tangents; the rescaled row additionally matches the average target displacement of each branch to the default setting.
All rows share the sampler and evaluator of \cref{tab:qm9-ablation-full}; TangentMol entries are means over three training runs, and the other rows are single training runs.}
\label{tab:qm9-extra-ablation}
\small
\resizebox{\linewidth}{!}{%
\begin{tabular}{lcccccc}
\toprule
Configuration / objective & $\mathrm{NFE}$ & \shortstack{Connected\\validity $\uparrow$} & \shortstack{Mol.\\stability $\uparrow$} & FCD $\downarrow$ & Energy $\downarrow$ & Strain $\downarrow$ \\
\midrule
VEDA-FS (300 epochs) & 4   & 53.3 & 49.1 & 6.54 & 165.03 & 128.30 \\
VEDA-FS (300 epochs) & 8   & 92.7 & 91.6 & 4.15 & 55.69  & 19.61 \\
VEDA-FS (300 epochs) & 16  & 98.9 & 98.7 & 2.91 & 44.35  & 11.09 \\
VEDA-FS (300 epochs) & 100 & 99.7 & 99.7 & 1.60 & 33.90  & 9.21 \\
\midrule
VEDA-FS (520 epochs) & 4   & 57.2 & 51.6 & 6.08 & 160.71 & 121.43 \\
VEDA-FS (520 epochs) & 8   & 93.6 & 92.4 & 4.47 & 56.03  & 18.56 \\
VEDA-FS (520 epochs) & 16  & 99.1 & 99.0 & 3.16 & 44.90  & 11.04 \\
VEDA-FS (520 epochs) & 100 & 99.7 & 99.7 & 1.76 & 35.38  & 9.46 \\
\midrule
TangentMol & 4   & 79.3 & 78.1 & 1.41 & 78.11 & 52.86 \\
TangentMol & 8   & 93.3 & 94.1 & 0.99 & 38.09 & 17.67 \\
TangentMol & 16  & 96.1 & 96.5 & 1.57 & 26.58 & 12.22 \\
TangentMol & 100 & 98.8 & 98.2 & 2.30 & 23.78 & 9.61 \\
\midrule
TangentMol, no normalization & 4   & 73.5 & 69.6 & 2.93 & 107.60 & 79.01 \\
TangentMol, no normalization & 8   & 92.6 & 93.1 & 1.75 & 50.85  & 23.13 \\
TangentMol, no normalization & 16  & 94.7 & 96.5 & 1.11 & 33.25  & 14.06 \\
TangentMol, no normalization & 100 & 97.6 & 97.1 & 2.38 & 25.88  & 10.61 \\
\midrule
TangentMol, no normalization, rescaled & 4   & 69.9 & 66.5 & 2.90 & 127.80 & 99.46 \\
TangentMol, no normalization, rescaled & 8   & 90.1 & 91.0 & 2.02 & 57.28  & 29.23 \\
TangentMol, no normalization, rescaled & 16  & 92.7 & 95.5 & 1.24 & 36.20  & 16.45 \\
TangentMol, no normalization, rescaled & 100 & 96.9 & 98.1 & 2.18 & 26.01  & 9.63 \\
\bottomrule
\end{tabular}}
\end{table}

\clearpage
\subsection{CrossDocked operating points}

\label{app:crossdocked-results}

Table~\ref{tab:crossdocked-all} reports the guided and unguided CrossDocked evaluations used in the target-aware comparison.
All PocketVE and TangentMol rows use the generalized-arcsin $(2.2,0.57)$ schedule. The CFG=5 rows at 10, 20, and 30 steps use 100 requested ligands for each of 100 pockets (10,000 per row); every other PocketVE and TangentMol operating point uses 10 ligands for each pocket (1,000 per row).
Sampling times in \cref{sec:target-aware-generality} were measured on one A100 GPU with batch size 10, excluding docking and post-processing.
The PAFlow rows use its own sampler with 20 and 50 steps and its own classifier guidance rather than classifier-free guidance, with 100 requested ligands for each of the same 100 pockets.
We score the original generated conformers with GenBench3D~\citep{baillif2024benchmarking} (commit \texttt{0926bc66}) and average Validity3D percentages equally across pockets.
We rebuild the reference cache from the 100,000 records in the \href{https://figshare.com/articles/dataset/26139496}{official GenBench3D archive} (\path{genbench3D/crossdocked_ligands_train.sdf}, \texttt{removeHs=True}).
We require 50 observations per pattern and use a $q$-value threshold of 0.001, with KDE bandwidths of 0.01 for bond lengths and 1.0 for angles. We disable generalized patterns and exclude hydrogens and torsions from Validity3D.
Molecule stability measures valence separately.
At $\mathrm{CFG}=5$, TangentMol improves Validity3D, clash-free rate, and strain over PocketVE at all five budgets.
Increasing TangentMol's CFG to 10 yields Validity3D of 54.98\%, 73.09\%, and 75.83\% at 10, 20, and 30 steps, respectively, below CFG 5 in each 10,000-ligand comparison.
Without guidance, TangentMol improves Validity3D at every budget except 50 steps and improves clash-free rate only at 10 steps. It has higher molecule stability, lower QED, and less favorable Vina scores throughout.
PAFlow attains high clash-free rates and the most favorable Vina scores, but its Validity3D (22.86\% at 20 steps and 38.93\% at 50 steps) is below every guided TangentMol setting, and its median strain (3,885.1 and 1,994.0) is higher than that of every PocketVE and TangentMol setting.

\begin{table}[ht]
\centering
\caption{CrossDocked operating points for PocketVE, TangentMol, and PAFlow.
PAFlow uses classifier guidance instead of classifier-free guidance, so its CFG entry is a dash.
Molecule stability, Validity3D, and clash-free rate are percentages; strain is the median strain energy.
Vina Score and Vina Min are reported as medians. Lower is better for strain and the Vina metrics; higher is better for the remaining metrics.}
\label{tab:crossdocked-all}
\tiny
\resizebox{\linewidth}{!}{%
\begin{tabular}{lccccccccccc}
\toprule
Method & Steps & CFG & $N_{\mathrm{req}}$ & \shortstack{Mol.\\stable} & Validity3D & \shortstack{Clash-\\free} & Strain & QED & SA & \shortstack{Vina\\score} & \shortstack{Vina\\min} \\
\midrule
PocketVE   & 10  & 0 & 1{,}000  & 8.6  & 32.27 & 69.31 & 1,510.5 & 0.42 & 0.58 & -4.83 & -5.59 \\
TangentMol & 10  & 0 & 1{,}000  & 19.8 & 46.46 & 74.34 & 730.7   & 0.37 & 0.61 & -4.65 & -5.24 \\
PocketVE   & 10  & 5 & 10{,}000 & 5.9  & 36.78 & 81.17 & 1,201.5 & 0.52 & 0.61 & -6.29 & -6.72 \\
TangentMol & 10  & 5 & 10{,}000 & 17.9 & 60.77 & 90.90 & 289.4   & 0.58 & 0.66 & -6.49 & -6.78 \\
PocketVE   & 20  & 0 & 1{,}000  & 19.5 & 54.46 & 84.30 & 530.9   & 0.49 & 0.60 & -6.17 & -6.54 \\
TangentMol & 20  & 0 & 1{,}000  & 31.5 & 57.91 & 81.56 & 511.7   & 0.39 & 0.59 & -5.44 & -5.90 \\
PocketVE   & 20  & 5 & 10{,}000 & 13.9 & 52.64 & 90.30 & 388.5   & 0.59 & 0.66 & -7.29 & -7.67 \\
TangentMol & 20  & 5 & 10{,}000 & 28.0 & 74.58 & 92.64 & 156.4   & 0.61 & 0.69 & -7.15 & -7.48 \\
PAFlow     & 20  & \dashcell & 10{,}000 & 0.6 & 22.86 & 96.70 & 3,885.1 & 0.46 & 0.57 & -8.47 & -8.35 \\
PocketVE   & 30  & 0 & 1{,}000  & 24.9 & 63.93 & 88.06 & 348.9   & 0.48 & 0.62 & -6.50 & -6.91 \\
TangentMol & 30  & 0 & 1{,}000  & 40.4 & 64.81 & 86.40 & 338.4   & 0.38 & 0.60 & -5.70 & -5.99 \\
PocketVE   & 30  & 5 & 10{,}000 & 20.1 & 62.89 & 91.54 & 234.0   & 0.60 & 0.68 & -7.50 & -7.84 \\
TangentMol & 30  & 5 & 10{,}000 & 31.4 & 77.37 & 93.07 & 127.0   & 0.61 & 0.71 & -7.29 & -7.57 \\
PocketVE   & 50  & 0 & 1{,}000  & 33.1 & 75.14 & 88.74 & 214.5   & 0.50 & 0.63 & -6.46 & -6.92 \\
TangentMol & 50  & 0 & 1{,}000  & 45.4 & 72.66 & 86.86 & 257.3   & 0.39 & 0.59 & -5.65 & -6.01 \\
PocketVE   & 50  & 5 & 1{,}000  & 26.0 & 71.96 & 92.44 & 156.0   & 0.62 & 0.71 & -7.55 & -7.88 \\
TangentMol & 50  & 5 & 1{,}000  & 32.9 & 84.36 & 94.08 & 111.5   & 0.62 & 0.73 & -7.49 & -7.75 \\
PAFlow     & 50  & \dashcell & 10{,}000 & 1.7 & 38.93 & 96.38 & 1,994.0 & 0.49 & 0.57 & -8.89 & -8.97 \\
PocketVE   & 100 & 0 & 1{,}000  & 39.8 & 80.56 & 91.01 & 169.5   & 0.49 & 0.64 & -6.76 & -7.12 \\
TangentMol & 100 & 0 & 1{,}000  & 48.1 & 81.39 & 89.20 & 197.6   & 0.38 & 0.59 & -5.99 & -6.31 \\
PocketVE   & 100 & 5 & 1{,}000  & 33.5 & 80.79 & 93.89 & 121.6   & 0.62 & 0.72 & -7.86 & -8.14 \\
TangentMol & 100 & 5 & 1{,}000  & 36.2 & 83.45 & 94.41 & 99.3    & 0.61 & 0.74 & -7.72 & -7.90 \\
\bottomrule
\end{tabular}}
\end{table}

\Cref{tab:crossdocked-jsd} compares generated and reference ligand distributions for the $\mathrm{CFG}=5$ operating points in \cref{tab:crossdocked-results}.
At every matched budget, TangentMol lowers all four divergences relative to PocketVE; at 10 steps, Local, JSD-All-12\AA{}, JSD-CC-2\AA{}, and atom-type JS decrease from 0.442, 0.121, 0.414, and 0.101 to 0.277, 0.075, 0.280, and 0.089, respectively.
At 10 steps, TangentMol is also below IPDiff and both PAFlow budgets on all four metrics, and at 30 steps its distance JSDs approach those of 1000-step TargetDiff.

\begin{table}[H]
\centering
\caption{CrossDocked molecular-distribution divergences.
TargetDiff and IPDiff rows are reference values from the PocketVE benchmark~\citep{zhang2026pocketve}; the PAFlow rows are evaluated with the same protocol on the same 100 pockets.
PocketVE and TangentMol rows use $\mathrm{CFG}=5$ and the 10,000-ligand runs of \cref{tab:crossdocked-results}.
Local JSD averages the eight short-range pairwise-distance JSDs over $6$-$6|1,2,4$, $6$-$7|1,2,4$, and $6$-$8|1,2$.
JSD-All-12\AA{} pools intraligand atom-pair distances up to 12~\AA{}, JSD-CC-2\AA{} measures short-range carbon--carbon distances, and Atom is atom-type frequency JS. Lower is better; bold marks the better value within each matched-step PocketVE/TangentMol pair.}
\label{tab:crossdocked-jsd}
\small
\setlength{\tabcolsep}{4pt}
\begin{tabular}{lccccc}
\toprule
Method & Steps & Local $\downarrow$ & 12\AA{} $\downarrow$ & CC-2\AA{} $\downarrow$ & Atom $\downarrow$ \\
\midrule
TargetDiff & 1000 & 0.234 & 0.056 & 0.213 & 0.059 \\
IPDiff     & 1000 & 0.391 & 0.098 & 0.349 & 0.194 \\
PAFlow     & 50   & 0.452 & 0.141 & 0.460 & 0.227 \\
PAFlow     & 20   & 0.518 & 0.175 & 0.530 & 0.206 \\
\midrule
PocketVE   & 10 & 0.442 & 0.121 & 0.414 & 0.101 \\
TangentMol & 10 & \textbf{0.277} & \textbf{0.075} & \textbf{0.280} & \textbf{0.089} \\
\midrule
PocketVE   & 20 & 0.345 & 0.080 & 0.325 & 0.119 \\
TangentMol & 20 & \textbf{0.248} & \textbf{0.061} & \textbf{0.241} & \textbf{0.097} \\
\midrule
PocketVE   & 30 & 0.316 & 0.069 & 0.299 & 0.121 \\
TangentMol & 30 & \textbf{0.236} & \textbf{0.059} & \textbf{0.235} & \textbf{0.101} \\
\bottomrule
\end{tabular}
\end{table}

\subsection{GEOM-Drugs Revisited xTB results}
\label{app:geom-baselines}

Table~\ref{tab:geom-baselines} reports the GEOM-Drugs Revisited xTB evaluation.
This evaluator is separate from the MMFF-style evaluation in \cref{tab:geom-results} because the two protocols use different energy and RMSD definitions.
The column layout follows the prior VEDA xTB table~\citep{zhang2026veda}: bond length is the mean absolute error in units of $10^{-2}$~\AA, and $\Delta E_{\mathrm{relax}}$ and RMSD compare each generated conformer with its GFN2-xTB relaxation.
For methods evaluated on five subsets, the second line of each entry is the standard deviation across subsets.
SemlaFlow, FlowMol2, FlowMol3, MiDi, and EQGAT-diff use 5,000 molecules in five subsets of 1,000; FlowMol2 is the CTMC sampler.
MiDi uses 200 or 500 discrete sampling updates from its 500-step process.
EQGAT-diff uses 100, 200, 300, or 500 sampling updates.
TangentMol requests 5,000 molecules, whereas VEDA and VEDA-FS request 1,000 each and are reported as single values without standard deviations.
The table omits energy and RMSD when no molecule completes relaxation. The xTB panel in \cref{fig:low-nfe-curves} reports medians over completed relaxations and omits points with fewer than 100 completions.

\begin{table}[t]
\centering
\caption{GEOM-Drugs Revisited xTB results.
MS, V\&C, and atom stability are higher-is-better; all other columns are lower-is-better.
The second line is the standard deviation across five evaluation subsets. VEDA and VEDA-FS use 1,000 molecules and report single values.}
\label{tab:geom-baselines}
\scriptsize
\setlength{\tabcolsep}{2.2pt}
\newcommand{\cellstack}[1]{%
  \begingroup
  \renewcommand{\arraystretch}{0.75}%
  \begin{tabular}[t]{@{}c@{}}#1\end{tabular}%
  \endgroup}
\resizebox{\linewidth}{!}{%
\renewcommand{\arraystretch}{0.9}%
\begin{tabular}{lccccccccccc}
\toprule
Method & $\mathrm{NFE}$ & MS $\uparrow$ & V\&C $\uparrow$ & \shortstack{Atom\\stability} $\uparrow$ & \shortstack{Bond\\length\\($\times10^{-2}$)} $\downarrow$ & \shortstack{Bond\\angles} $\downarrow$ & Torsions $\downarrow$ & \shortstack{Median\\$\Delta E_{\mathrm{relax}}$} $\downarrow$ & \shortstack{Mean\\$\Delta E_{\mathrm{relax}}$} $\downarrow$ & \shortstack{Median\\RMSD} $\downarrow$ & \shortstack{Mean\\RMSD} $\downarrow$ \\
\midrule
SemlaFlow & 4 & \cellstack{.000\\\scriptsize$\pm$.000} & \cellstack{.008\\\scriptsize$\pm$.005} & \cellstack{.690\\\scriptsize$\pm$.008} & \cellstack{30.54\\\scriptsize$\pm$.64} & \cellstack{16.07\\\scriptsize$\pm$.24} & \cellstack{42.23\\\scriptsize$\pm$.84} & \cellstack{923.60\\\scriptsize$\pm$171.05} & \cellstack{1238.33\\\scriptsize$\pm$558.07} & \cellstack{1.031\\\scriptsize$\pm$.282} & \cellstack{1.005\\\scriptsize$\pm$.251} \\
SemlaFlow & 8 & \cellstack{.278\\\scriptsize$\pm$.043} & \cellstack{.387\\\scriptsize$\pm$.050} & \cellstack{.950\\\scriptsize$\pm$.004} & \cellstack{8.71\\\scriptsize$\pm$.47} & \cellstack{5.18\\\scriptsize$\pm$.26} & \cellstack{19.78\\\scriptsize$\pm$1.11} & \cellstack{155.65\\\scriptsize$\pm$20.61} & \cellstack{342.17\\\scriptsize$\pm$46.37} & \cellstack{.664\\\scriptsize$\pm$.044} & \cellstack{.737\\\scriptsize$\pm$.057} \\
SemlaFlow & 16 & \cellstack{.914\\\scriptsize$\pm$.015} & \cellstack{.873\\\scriptsize$\pm$.022} & \cellstack{.998\\\scriptsize$\pm$.000} & \cellstack{3.50\\\scriptsize$\pm$.10} & \cellstack{2.37\\\scriptsize$\pm$.09} & \cellstack{9.63\\\scriptsize$\pm$.54} & \cellstack{47.31\\\scriptsize$\pm$5.11} & \cellstack{99.03\\\scriptsize$\pm$15.56} & \cellstack{.479\\\scriptsize$\pm$.053} & \cellstack{.570\\\scriptsize$\pm$.040} \\
SemlaFlow & 30 & \cellstack{.961\\\scriptsize$\pm$.012} & \cellstack{.894\\\scriptsize$\pm$.019} & \cellstack{.999\\\scriptsize$\pm$.000} & \cellstack{3.18\\\scriptsize$\pm$.06} & \cellstack{2.15\\\scriptsize$\pm$.07} & \cellstack{7.51\\\scriptsize$\pm$.52} & \cellstack{37.98\\\scriptsize$\pm$4.64} & \cellstack{92.49\\\scriptsize$\pm$21.45} & \cellstack{.352\\\scriptsize$\pm$.058} & \cellstack{.474\\\scriptsize$\pm$.051} \\
SemlaFlow & 50 & \cellstack{.970\\\scriptsize$\pm$.008} & \cellstack{.910\\\scriptsize$\pm$.018} & \cellstack{.999\\\scriptsize$\pm$.000} & \cellstack{3.03\\\scriptsize$\pm$.06} & \cellstack{2.06\\\scriptsize$\pm$.06} & \cellstack{6.51\\\scriptsize$\pm$.38} & \cellstack{33.81\\\scriptsize$\pm$4.06} & \cellstack{98.33\\\scriptsize$\pm$29.09} & \cellstack{.290\\\scriptsize$\pm$.048} & \cellstack{.419\\\scriptsize$\pm$.041} \\
SemlaFlow & 100 & \cellstack{.977\\\scriptsize$\pm$.006} & \cellstack{.923\\\scriptsize$\pm$.014} & \cellstack{.999\\\scriptsize$\pm$.000} & \cellstack{2.94\\\scriptsize$\pm$.02} & \cellstack{1.97\\\scriptsize$\pm$.04} & \cellstack{5.67\\\scriptsize$\pm$.39} & \cellstack{31.91\\\scriptsize$\pm$3.10} & \cellstack{88.94\\\scriptsize$\pm$22.00} & \cellstack{.246\\\scriptsize$\pm$.043} & \cellstack{.376\\\scriptsize$\pm$.043} \\
\midrule
FlowMol2 & 4 & \cellstack{.000\\\scriptsize$\pm$.000} & \cellstack{.000\\\scriptsize$\pm$.001} & \cellstack{.667\\\scriptsize$\pm$.003} & \cellstack{34.88\\\scriptsize$\pm$.47} & \cellstack{17.90\\\scriptsize$\pm$.16} & \cellstack{47.03\\\scriptsize$\pm$.70} & \cellstack{89.56\\\scriptsize$\pm$179.11} & \cellstack{89.56\\\scriptsize$\pm$179.11} & \cellstack{.210\\\scriptsize$\pm$.419} & \cellstack{.210\\\scriptsize$\pm$.419} \\
FlowMol2 & 8 & \cellstack{.010\\\scriptsize$\pm$.003} & \cellstack{.030\\\scriptsize$\pm$.004} & \cellstack{.851\\\scriptsize$\pm$.001} & \cellstack{15.23\\\scriptsize$\pm$.28} & \cellstack{10.30\\\scriptsize$\pm$.11} & \cellstack{38.66\\\scriptsize$\pm$.27} & \cellstack{159.53\\\scriptsize$\pm$24.79} & \cellstack{194.05\\\scriptsize$\pm$40.07} & \cellstack{1.127\\\scriptsize$\pm$.109} & \cellstack{1.183\\\scriptsize$\pm$.115} \\
FlowMol2 & 16 & \cellstack{.347\\\scriptsize$\pm$.019} & \cellstack{.304\\\scriptsize$\pm$.011} & \cellstack{.964\\\scriptsize$\pm$.001} & \cellstack{4.78\\\scriptsize$\pm$.10} & \cellstack{4.13\\\scriptsize$\pm$.06} & \cellstack{24.89\\\scriptsize$\pm$.26} & \cellstack{55.60\\\scriptsize$\pm$4.09} & \cellstack{74.70\\\scriptsize$\pm$3.54} & \cellstack{1.035\\\scriptsize$\pm$.027} & \cellstack{1.092\\\scriptsize$\pm$.018} \\
FlowMol2 & 30 & \cellstack{.586\\\scriptsize$\pm$.005} & \cellstack{.489\\\scriptsize$\pm$.009} & \cellstack{.982\\\scriptsize$\pm$.001} & \cellstack{2.89\\\scriptsize$\pm$.11} & \cellstack{2.66\\\scriptsize$\pm$.04} & \cellstack{19.28\\\scriptsize$\pm$.31} & \cellstack{30.50\\\scriptsize$\pm$.93} & \cellstack{44.21\\\scriptsize$\pm$1.83} & \cellstack{.999\\\scriptsize$\pm$.014} & \cellstack{1.052\\\scriptsize$\pm$.013} \\
FlowMol2 & 50 & \cellstack{.799\\\scriptsize$\pm$.003} & \cellstack{.635\\\scriptsize$\pm$.011} & \cellstack{.993\\\scriptsize$\pm$.000} & \cellstack{1.85\\\scriptsize$\pm$.04} & \cellstack{1.99\\\scriptsize$\pm$.03} & \cellstack{16.43\\\scriptsize$\pm$.29} & \cellstack{22.49\\\scriptsize$\pm$.47} & \cellstack{31.58\\\scriptsize$\pm$1.06} & \cellstack{.964\\\scriptsize$\pm$.015} & \cellstack{1.017\\\scriptsize$\pm$.013} \\
FlowMol2 & 100 & \cellstack{.910\\\scriptsize$\pm$.005} & \cellstack{.721\\\scriptsize$\pm$.020} & \cellstack{.997\\\scriptsize$\pm$.000} & \cellstack{1.46\\\scriptsize$\pm$.02} & \cellstack{1.72\\\scriptsize$\pm$.01} & \cellstack{15.14\\\scriptsize$\pm$.12} & \cellstack{19.14\\\scriptsize$\pm$.40} & \cellstack{25.89\\\scriptsize$\pm$.57} & \cellstack{.974\\\scriptsize$\pm$.013} & \cellstack{1.028\\\scriptsize$\pm$.008} \\
FlowMol2 & 250 & \cellstack{.949\\\scriptsize$\pm$.005} & \cellstack{.755\\\scriptsize$\pm$.014} & \cellstack{.999\\\scriptsize$\pm$.000} & \cellstack{1.28\\\scriptsize$\pm$.01} & \cellstack{1.57\\\scriptsize$\pm$.01} & \cellstack{14.56\\\scriptsize$\pm$.19} & \cellstack{17.50\\\scriptsize$\pm$.31} & \cellstack{23.15\\\scriptsize$\pm$.46} & \cellstack{.952\\\scriptsize$\pm$.015} & \cellstack{1.001\\\scriptsize$\pm$.012} \\
\midrule
FlowMol3 & 4 & \cellstack{.000\\\scriptsize$\pm$.000} & \cellstack{.001\\\scriptsize$\pm$.001} & \cellstack{.565\\\scriptsize$\pm$.005} & \cellstack{41.41\\\scriptsize$\pm$.48} & \cellstack{20.46\\\scriptsize$\pm$.28} & \cellstack{48.50\\\scriptsize$\pm$.84} & \cellstack{891.28\\\scriptsize$\pm$1091.80} & \cellstack{891.28\\\scriptsize$\pm$1091.80} & \cellstack{.485\\\scriptsize$\pm$.621} & \cellstack{.485\\\scriptsize$\pm$.621} \\
FlowMol3 & 8 & \cellstack{.035\\\scriptsize$\pm$.004} & \cellstack{.093\\\scriptsize$\pm$.009} & \cellstack{.857\\\scriptsize$\pm$.002} & \cellstack{16.45\\\scriptsize$\pm$.22} & \cellstack{9.98\\\scriptsize$\pm$.06} & \cellstack{31.01\\\scriptsize$\pm$.43} & \cellstack{321.74\\\scriptsize$\pm$24.26} & \cellstack{796.49\\\scriptsize$\pm$124.65} & \cellstack{.838\\\scriptsize$\pm$.036} & \cellstack{.865\\\scriptsize$\pm$.018} \\
FlowMol3 & 16 & \cellstack{.473\\\scriptsize$\pm$.008} & \cellstack{.554\\\scriptsize$\pm$.009} & \cellstack{.964\\\scriptsize$\pm$.001} & \cellstack{5.09\\\scriptsize$\pm$.10} & \cellstack{3.78\\\scriptsize$\pm$.06} & \cellstack{17.19\\\scriptsize$\pm$.08} & \cellstack{42.78\\\scriptsize$\pm$6.51} & \cellstack{249.01\\\scriptsize$\pm$24.74} & \cellstack{.679\\\scriptsize$\pm$.009} & \cellstack{.748\\\scriptsize$\pm$.011} \\
FlowMol3 & 30 & \cellstack{.843\\\scriptsize$\pm$.007} & \cellstack{.843\\\scriptsize$\pm$.010} & \cellstack{.992\\\scriptsize$\pm$.000} & \cellstack{1.98\\\scriptsize$\pm$.04} & \cellstack{1.72\\\scriptsize$\pm$.03} & \cellstack{9.90\\\scriptsize$\pm$.21} & \cellstack{8.83\\\scriptsize$\pm$.29} & \cellstack{63.18\\\scriptsize$\pm$9.50} & \cellstack{.552\\\scriptsize$\pm$.019} & \cellstack{.622\\\scriptsize$\pm$.015} \\
FlowMol3 & 50 & \cellstack{.983\\\scriptsize$\pm$.003} & \cellstack{.965\\\scriptsize$\pm$.005} & \cellstack{.999\\\scriptsize$\pm$.000} & \cellstack{1.12\\\scriptsize$\pm$.03} & \cellstack{1.00\\\scriptsize$\pm$.02} & \cellstack{6.02\\\scriptsize$\pm$.16} & \cellstack{5.05\\\scriptsize$\pm$.05} & \cellstack{25.72\\\scriptsize$\pm$14.68} & \cellstack{.389\\\scriptsize$\pm$.012} & \cellstack{.489\\\scriptsize$\pm$.011} \\
FlowMol3 & 100 & \cellstack{.998\\\scriptsize$\pm$.002} & \cellstack{.990\\\scriptsize$\pm$.002} & \cellstack{1.000\\\scriptsize$\pm$.000} & \cellstack{.99\\\scriptsize$\pm$.01} & \cellstack{.87\\\scriptsize$\pm$.01} & \cellstack{4.53\\\scriptsize$\pm$.10} & \cellstack{4.49\\\scriptsize$\pm$.08} & \cellstack{6.73\\\scriptsize$\pm$.69} & \cellstack{.313\\\scriptsize$\pm$.011} & \cellstack{.421\\\scriptsize$\pm$.009} \\
FlowMol3 & 250 & \cellstack{.999\\\scriptsize$\pm$.001} & \cellstack{.993\\\scriptsize$\pm$.001} & \cellstack{1.000\\\scriptsize$\pm$.000} & \cellstack{1.00\\\scriptsize$\pm$.00} & \cellstack{.86\\\scriptsize$\pm$.00} & \cellstack{4.02\\\scriptsize$\pm$.06} & \cellstack{4.61\\\scriptsize$\pm$.06} & \cellstack{7.43\\\scriptsize$\pm$2.67} & \cellstack{.282\\\scriptsize$\pm$.006} & \cellstack{.393\\\scriptsize$\pm$.008} \\
\midrule
EQGAT-diff & 100 & \cellstack{.397\\\scriptsize$\pm$.015} & \cellstack{.414\\\scriptsize$\pm$.012} & \cellstack{.925\\\scriptsize$\pm$.003} & \cellstack{8.91\\\scriptsize$\pm$.42} & \cellstack{7.32\\\scriptsize$\pm$.14} & \cellstack{26.08\\\scriptsize$\pm$.36} & \cellstack{19.32\\\scriptsize$\pm$.81} & \cellstack{37.77\\\scriptsize$\pm$1.72} & \cellstack{.518\\\scriptsize$\pm$.016} & \cellstack{.598\\\scriptsize$\pm$.014} \\
EQGAT-diff & 200 & \cellstack{.496\\\scriptsize$\pm$.015} & \cellstack{.514\\\scriptsize$\pm$.018} & \cellstack{.938\\\scriptsize$\pm$.006} & \cellstack{7.65\\\scriptsize$\pm$.81} & \cellstack{6.64\\\scriptsize$\pm$.42} & \cellstack{24.73\\\scriptsize$\pm$1.42} & \cellstack{15.55\\\scriptsize$\pm$.78} & \cellstack{28.69\\\scriptsize$\pm$1.18} & \cellstack{.492\\\scriptsize$\pm$.012} & \cellstack{.551\\\scriptsize$\pm$.015} \\
EQGAT-diff & 300 & \cellstack{.832\\\scriptsize$\pm$.010} & \cellstack{.825\\\scriptsize$\pm$.008} & \cellstack{.993\\\scriptsize$\pm$.000} & \cellstack{1.49\\\scriptsize$\pm$.07} & \cellstack{1.82\\\scriptsize$\pm$.05} & \cellstack{11.78\\\scriptsize$\pm$.17} & \cellstack{7.28\\\scriptsize$\pm$.20} & \cellstack{14.40\\\scriptsize$\pm$.39} & \cellstack{.426\\\scriptsize$\pm$.013} & \cellstack{.510\\\scriptsize$\pm$.006} \\
EQGAT-diff & 500 & \cellstack{.903\\\scriptsize$\pm$.008} & \cellstack{.828\\\scriptsize$\pm$.010} & \cellstack{.997\\\scriptsize$\pm$.000} & \cellstack{.97\\\scriptsize$\pm$.02} & \cellstack{1.13\\\scriptsize$\pm$.02} & \cellstack{8.73\\\scriptsize$\pm$.13} & \cellstack{6.64\\\scriptsize$\pm$.17} & \cellstack{11.21\\\scriptsize$\pm$.52} & \cellstack{.607\\\scriptsize$\pm$.014} & \cellstack{.683\\\scriptsize$\pm$.014} \\
\midrule
MiDi & 200 & \cellstack{.457\\\scriptsize$\pm$.102} & \cellstack{.472\\\scriptsize$\pm$.111} & \cellstack{.976\\\scriptsize$\pm$.002} & \cellstack{3.48\\\scriptsize$\pm$.23} & \cellstack{2.53\\\scriptsize$\pm$.15} & \cellstack{14.34\\\scriptsize$\pm$1.89} & \cellstack{27.18\\\scriptsize$\pm$11.32} & \cellstack{50.34\\\scriptsize$\pm$15.06} & \cellstack{.905\\\scriptsize$\pm$.195} & \cellstack{.968\\\scriptsize$\pm$.190} \\
MiDi & 500 & \cellstack{.856\\\scriptsize$\pm$.038} & \cellstack{.717\\\scriptsize$\pm$.086} & \cellstack{.996\\\scriptsize$\pm$.000} & \cellstack{1.71\\\scriptsize$\pm$.09} & \cellstack{1.61\\\scriptsize$\pm$.11} & \cellstack{11.08\\\scriptsize$\pm$1.81} & \cellstack{19.18\\\scriptsize$\pm$7.99} & \cellstack{30.27\\\scriptsize$\pm$10.10} & \cellstack{.836\\\scriptsize$\pm$.202} & \cellstack{.911\\\scriptsize$\pm$.196} \\
\midrule
VEDA & 4 & .000 & .000 & .420 & 36.78 & 19.96 & 51.79 & \dashcell & \dashcell & \dashcell & \dashcell \\
VEDA & 8 & .087 & .247 & .805 & 15.72 & 11.80 & 36.28 & 476.68 & 584.32 & .830 & .837 \\
VEDA & 16 & .329 & .661 & .949 & 5.61 & 4.38 & 20.01 & 135.72 & 224.37 & .714 & .755 \\
VEDA & 30 & .835 & .912 & .993 & 1.37 & 1.23 & 10.00 & 9.33 & 24.71 & .464 & .548 \\
VEDA & 50 & .964 & .964 & .999 & .75 & .65 & 5.92 & 2.68 & 7.10 & .250 & .378 \\
VEDA & 100 & .991 & .982 & 1.000 & .61 & .42 & 3.15 & 1.45 & 2.59 & .109 & .212 \\
\midrule
VEDA-FS & 4 & .071 & .424 & .861 & 12.78 & 9.44 & 28.98 & 349.80 & 534.52 & .701 & .798 \\
VEDA-FS & 8 & .586 & .937 & .981 & 3.11 & 3.11 & 18.25 & 64.87 & 89.72 & .625 & .675 \\
VEDA-FS & 16 & .923 & .971 & .998 & 1.23 & 1.42 & 12.44 & 12.02 & 20.12 & .548 & .625 \\
VEDA-FS & 30 & .979 & .947 & .999 & .78 & .87 & 8.36 & 4.95 & 8.21 & .452 & .544 \\
VEDA-FS & 50 & .987 & .977 & 1.000 & .65 & .69 & 6.49 & 3.08 & 4.92 & .322 & .447 \\
VEDA-FS & 100 & .996 & .987 & 1.000 & .59 & .54 & 4.32 & 1.87 & 2.87 & .188 & .306 \\
\midrule
TangentMol & 4 & \cellstack{.247\\\scriptsize$\pm$.045} & \cellstack{.678\\\scriptsize$\pm$.028} & \cellstack{.944\\\scriptsize$\pm$.006} & \cellstack{7.83\\\scriptsize$\pm$.36} & \cellstack{6.30\\\scriptsize$\pm$.28} & \cellstack{24.42\\\scriptsize$\pm$.91} & \cellstack{197.37\\\scriptsize$\pm$41.14} & \cellstack{323.86\\\scriptsize$\pm$73.74} & \cellstack{.757\\\scriptsize$\pm$.055} & \cellstack{.812\\\scriptsize$\pm$.043} \\
TangentMol & 8 & \cellstack{.774\\\scriptsize$\pm$.039} & \cellstack{.943\\\scriptsize$\pm$.014} & \cellstack{.993\\\scriptsize$\pm$.001} & \cellstack{2.21\\\scriptsize$\pm$.12} & \cellstack{2.21\\\scriptsize$\pm$.12} & \cellstack{15.14\\\scriptsize$\pm$.61} & \cellstack{30.55\\\scriptsize$\pm$7.28} & \cellstack{48.84\\\scriptsize$\pm$8.22} & \cellstack{.656\\\scriptsize$\pm$.056} & \cellstack{.713\\\scriptsize$\pm$.047} \\
TangentMol & 16 & \cellstack{.907\\\scriptsize$\pm$.014} & \cellstack{.958\\\scriptsize$\pm$.008} & \cellstack{.997\\\scriptsize$\pm$.000} & \cellstack{1.18\\\scriptsize$\pm$.04} & \cellstack{1.24\\\scriptsize$\pm$.04} & \cellstack{10.64\\\scriptsize$\pm$.56} & \cellstack{10.63\\\scriptsize$\pm$1.67} & \cellstack{17.18\\\scriptsize$\pm$1.83} & \cellstack{.665\\\scriptsize$\pm$.044} & \cellstack{.715\\\scriptsize$\pm$.043} \\
TangentMol & 30 & \cellstack{.966\\\scriptsize$\pm$.007} & \cellstack{.976\\\scriptsize$\pm$.006} & \cellstack{.999\\\scriptsize$\pm$.000} & \cellstack{.83\\\scriptsize$\pm$.03} & \cellstack{.84\\\scriptsize$\pm$.04} & \cellstack{6.87\\\scriptsize$\pm$.55} & \cellstack{5.02\\\scriptsize$\pm$1.06} & \cellstack{7.96\\\scriptsize$\pm$1.22} & \cellstack{.470\\\scriptsize$\pm$.067} & \cellstack{.565\\\scriptsize$\pm$.061} \\
TangentMol & 50 & \cellstack{.979\\\scriptsize$\pm$.007} & \cellstack{.985\\\scriptsize$\pm$.003} & \cellstack{.999\\\scriptsize$\pm$.000} & \cellstack{.79\\\scriptsize$\pm$.04} & \cellstack{.72\\\scriptsize$\pm$.04} & \cellstack{5.16\\\scriptsize$\pm$.36} & \cellstack{3.48\\\scriptsize$\pm$.66} & \cellstack{5.64\\\scriptsize$\pm$1.00} & \cellstack{.308\\\scriptsize$\pm$.065} & \cellstack{.436\\\scriptsize$\pm$.053} \\
TangentMol & 100 & \cellstack{.990\\\scriptsize$\pm$.003} & \cellstack{.985\\\scriptsize$\pm$.004} & \cellstack{1.000\\\scriptsize$\pm$.000} & \cellstack{.75\\\scriptsize$\pm$.04} & \cellstack{.63\\\scriptsize$\pm$.04} & \cellstack{3.70\\\scriptsize$\pm$.27} & \cellstack{2.55\\\scriptsize$\pm$.42} & \cellstack{4.09\\\scriptsize$\pm$.74} & \cellstack{.180\\\scriptsize$\pm$.026} & \cellstack{.302\\\scriptsize$\pm$.033} \\
\bottomrule
\end{tabular}}
\end{table}

\input{sections/A_additional_experiments}



%% file: sections/A_additional_experiments.tex
\clearpage
\subsection{Prediction stability at categorical updates}
\label{app:transition-stability}

We compare VEDA-FS with the coordinate tangent (X) against the same configuration with coordinate and logit tangents (X+Z).
For each dataset, both models start from the same 1,000 validation states on 8- and 16-step grids with initial noise levels $t_0\in\{0.45,0.65,1.0\}$.
Each model follows its own trajectory and categorical jump set. We pool entries and steps using their actual counts, restricting the evaluation to entries whose categorical input changes.
For true bonds, clean labels select nonzero bond types on unique $i<j$ pairs.

For consecutive clean-category distributions $p$ and $q$, we measure argmax agreement and Jensen--Shannon divergence,
\begin{equation}
    \begin{aligned}
    A(p,q)&=\mathbf{1}[\argmax p=\argmax q],\\
    \operatorname{JS}(p,q)
    &=\tfrac12\KL(p\|m)+\tfrac12\KL(q\|m),\qquad m=\tfrac12(p+q).
    \end{aligned}
    \label{eq:transition-stability}
\end{equation}
Agreement is reported as a percentage; JS uses raw softmax probabilities and natural logarithms, with units of nats.
The tables scale JS by $10^{-3}$ nats. We compare consecutive actual network calls, including the next call's coordinate and categorical noise injection. The final update uses an extra diagnostic probe at the saved successor time; this probe is not counted as sampling NFE.
The metrics describe prediction stability along reverse updates, during which coordinates and time also change. They do not isolate the effect of changing the categorical input alone.

\paragraph{Diagnostic protocol.}
We disable adaptive categorical noise and set categorical noise level 1. The training-matched categorical schedules are \texttt{log\_uniform\_power:0.5} on QM9 and \texttt{log\_uniform} on GEOM-Drugs.
This differs from the EDM categorical schedule with adaptive noise used for the generation ablations.
At low NFE, the QM9 diagnostic has frequent atom changes and Euler transition-row saturation; the results characterize this diagnostic protocol.
All intervals below are paired whole-molecule bootstrap 95\% intervals from 2,000 resamples, retaining each model's jump counts. They quantify molecule-level variability for the evaluated checkpoints.

\paragraph{Results.}
Atom agreement increases and atom JS decreases in all 12 settings. Bond results are mixed on QM9, while both bond metrics worsen on GEOM-Drugs.
The local fixed-category objective therefore improves atom prediction stability across the tested reverse updates, while bond stability does not show a uniform benefit.
\Cref{tab:transition-qm9-atom,tab:transition-qm9-bond,tab:transition-geom-atom,tab:transition-geom-bond} report all model-wise estimates; \cref{tab:transition-qm9-delta,tab:transition-geom-delta} give the paired differences.

\newcommand{\bootstat}[3]{\shortstack{$#1$\\[-1pt]{\scriptsize$[#2,#3]$}}}

\begin{table}[htbp]
\centering\small
\setlength{\tabcolsep}{4pt}
\caption{QM9 atom predictions at categorical updates. Entries are estimates with 95\% intervals. JS columns are in $10^{-3}$ nats.}
\label{tab:transition-qm9-atom}
\begin{tabular}{ccrrrr}
\toprule
Grid & $t_0$ & X agreement (\%) & X+Z agreement (\%) & X JS & X+Z JS \\
\midrule
8 & 0.45 & \bootstat{87.81}{87.53}{88.10} & \bootstat{89.73}{89.46}{89.99} & \bootstat{46.00}{45.30}{46.80} & \bootstat{42.50}{41.70}{43.30} \\
8 & 0.65 & \bootstat{86.90}{86.61}{87.18} & \bootstat{88.79}{88.52}{89.07} & \bootstat{47.60}{46.90}{48.40} & \bootstat{44.40}{43.60}{45.10} \\
8 & 1.00 & \bootstat{86.06}{85.77}{86.34} & \bootstat{88.43}{88.16}{88.69} & \bootstat{48.40}{47.70}{49.20} & \bootstat{45.10}{44.30}{45.90} \\
\midrule
16 & 0.45 & \bootstat{92.02}{91.81}{92.23} & \bootstat{93.09}{92.91}{93.28} & \bootstat{29.70}{29.10}{30.30} & \bootstat{27.90}{27.30}{28.40} \\
16 & 0.65 & \bootstat{91.46}{91.26}{91.67} & \bootstat{92.64}{92.45}{92.82} & \bootstat{30.20}{29.60}{30.70} & \bootstat{28.50}{27.90}{29.10} \\
16 & 1.00 & \bootstat{91.21}{91.01}{91.41} & \bootstat{92.44}{92.27}{92.62} & \bootstat{30.30}{29.80}{30.90} & \bootstat{28.60}{28.10}{29.20} \\
\bottomrule
\end{tabular}
\end{table}

\begin{table}[htbp]
\centering\small
\setlength{\tabcolsep}{4pt}
\caption{QM9 true-bond predictions at categorical updates. Entries are estimates with 95\% intervals. JS columns are in $10^{-3}$ nats.}
\label{tab:transition-qm9-bond}
\begin{tabular}{ccrrrr}
\toprule
Grid & $t_0$ & X agreement (\%) & X+Z agreement (\%) & X JS & X+Z JS \\
\midrule
8 & 0.45 & \bootstat{89.83}{89.58}{90.09} & \bootstat{90.75}{90.50}{91.00} & \bootstat{33.90}{33.30}{34.50} & \bootstat{33.00}{32.40}{33.60} \\
8 & 0.65 & \bootstat{92.40}{92.18}{92.62} & \bootstat{92.02}{91.80}{92.25} & \bootstat{28.70}{28.10}{29.20} & \bootstat{28.50}{28.00}{29.00} \\
8 & 1.00 & \bootstat{94.67}{94.49}{94.85} & \bootstat{94.05}{93.86}{94.25} & \bootstat{23.50}{23.10}{24.00} & \bootstat{23.70}{23.20}{24.20} \\
\midrule
16 & 0.45 & \bootstat{92.83}{92.65}{93.01} & \bootstat{93.13}{92.96}{93.30} & \bootstat{22.50}{22.10}{22.90} & \bootstat{23.00}{22.50}{23.40} \\
16 & 0.65 & \bootstat{94.50}{94.35}{94.66} & \bootstat{94.29}{94.13}{94.45} & \bootstat{19.40}{19.00}{19.70} & \bootstat{19.70}{19.30}{20.10} \\
16 & 1.00 & \bootstat{95.88}{95.74}{96.01} & \bootstat{95.49}{95.34}{95.62} & \bootstat{16.60}{16.30}{17.00} & \bootstat{17.10}{16.70}{17.50} \\
\bottomrule
\end{tabular}
\end{table}

\begin{table}[htbp]
\centering\small
\setlength{\tabcolsep}{4pt}
\caption{GEOM-Drugs atom predictions at categorical updates. Entries are estimates with 95\% intervals. JS columns are in $10^{-3}$ nats.}
\label{tab:transition-geom-atom}
\begin{tabular}{ccrrrr}
\toprule
Grid & $t_0$ & X agreement (\%) & X+Z agreement (\%) & X JS & X+Z JS \\
\midrule
8 & 0.45 & \bootstat{76.38}{76.14}{76.61} & \bootstat{79.37}{79.16}{79.58} & \bootstat{94.30}{93.60}{95.10} & \bootstat{89.10}{88.40}{89.80} \\
8 & 0.65 & \bootstat{75.43}{75.18}{75.65} & \bootstat{78.42}{78.18}{78.63} & \bootstat{95.00}{94.30}{95.70} & \bootstat{90.50}{89.80}{91.20} \\
8 & 1.00 & \bootstat{75.00}{74.76}{75.25} & \bootstat{77.96}{77.73}{78.19} & \bootstat{94.20}{93.50}{94.90} & \bootstat{90.20}{89.40}{90.90} \\
\midrule
16 & 0.45 & \bootstat{84.40}{84.21}{84.59} & \bootstat{86.53}{86.37}{86.70} & \bootstat{63.00}{62.30}{63.60} & \bootstat{58.70}{58.10}{59.30} \\
16 & 0.65 & \bootstat{83.86}{83.68}{84.02} & \bootstat{86.02}{85.86}{86.17} & \bootstat{63.70}{63.20}{64.30} & \bootstat{59.30}{58.80}{59.90} \\
16 & 1.00 & \bootstat{83.66}{83.49}{83.83} & \bootstat{85.59}{85.42}{85.74} & \bootstat{63.00}{62.40}{63.60} & \bootstat{59.60}{59.00}{60.20} \\
\bottomrule
\end{tabular}
\end{table}

\begin{table}[htbp]
\centering\small
\setlength{\tabcolsep}{4pt}
\caption{GEOM-Drugs true-bond predictions at categorical updates. Entries are estimates with 95\% intervals. JS columns are in $10^{-3}$ nats.}
\label{tab:transition-geom-bond}
\begin{tabular}{ccrrrr}
\toprule
Grid & $t_0$ & X agreement (\%) & X+Z agreement (\%) & X JS & X+Z JS \\
\midrule
8 & 0.45 & \bootstat{86.80}{86.57}{87.02} & \bootstat{86.36}{86.11}{86.58} & \bootstat{53.40}{52.60}{54.10} & \bootstat{56.00}{55.20}{56.70} \\
8 & 0.65 & \bootstat{91.72}{91.52}{91.91} & \bootstat{90.77}{90.57}{90.96} & \bootstat{38.20}{37.60}{38.80} & \bootstat{40.60}{40.00}{41.20} \\
8 & 1.00 & \bootstat{95.08}{94.94}{95.23} & \bootstat{94.22}{94.06}{94.37} & \bootstat{26.50}{26.00}{27.00} & \bootstat{28.40}{27.80}{28.90} \\
\midrule
16 & 0.45 & \bootstat{90.62}{90.45}{90.78} & \bootstat{90.45}{90.31}{90.60} & \bootstat{38.10}{37.60}{38.60} & \bootstat{39.40}{38.90}{39.90} \\
16 & 0.65 & \bootstat{93.80}{93.66}{93.93} & \bootstat{93.23}{93.10}{93.37} & \bootstat{28.30}{27.90}{28.80} & \bootstat{29.50}{29.00}{30.00} \\
16 & 1.00 & \bootstat{96.25}{96.14}{96.36} & \bootstat{95.71}{95.60}{95.82} & \bootstat{19.70}{19.40}{20.10} & \bootstat{20.70}{20.30}{21.10} \\
\bottomrule
\end{tabular}
\end{table}

\begin{table}[htbp]
\centering\small
\setlength{\tabcolsep}{4pt}
\caption{QM9 paired differences, X+Z minus X, with 95\% intervals. Agreement differences are percentage points; JS differences are in $10^{-3}$ nats. Differences are computed before rounding the model-wise estimates.}
\label{tab:transition-qm9-delta}
\begin{tabular}{ccrrrr}
\toprule
Grid & $t_0$ & Atom agreement $\Delta$ & Atom JS $\Delta$ & Bond agreement $\Delta$ & Bond JS $\Delta$ \\
\midrule
8 & 0.45 & \bootstat{+1.92}{+1.67}{+2.17} & \bootstat{-3.55}{-4.21}{-2.91} & \bootstat{+0.92}{+0.68}{+1.17} & \bootstat{-0.88}{-1.38}{-0.38} \\
8 & 0.65 & \bootstat{+1.89}{+1.64}{+2.16} & \bootstat{-3.24}{-3.92}{-2.56} & \bootstat{-0.38}{-0.62}{-0.15} & \bootstat{-0.20}{-0.65}{+0.26} \\
8 & 1.00 & \bootstat{+2.37}{+2.11}{+2.63} & \bootstat{-3.33}{-4.00}{-2.70} & \bootstat{-0.61}{-0.79}{-0.44} & \bootstat{+0.17}{-0.25}{+0.57} \\
\midrule
16 & 0.45 & \bootstat{+1.08}{+0.89}{+1.26} & \bootstat{-1.88}{-2.41}{-1.36} & \bootstat{+0.30}{+0.13}{+0.47} & \bootstat{+0.46}{+0.10}{+0.82} \\
16 & 0.65 & \bootstat{+1.18}{+0.99}{+1.36} & \bootstat{-1.67}{-2.21}{-1.16} & \bootstat{-0.22}{-0.37}{-0.05} & \bootstat{+0.30}{-0.03}{+0.63} \\
16 & 1.00 & \bootstat{+1.23}{+1.05}{+1.43} & \bootstat{-1.73}{-2.25}{-1.20} & \bootstat{-0.39}{-0.52}{-0.26} & \bootstat{+0.49}{+0.21}{+0.80} \\
\bottomrule
\end{tabular}
\end{table}

\begin{table}[htbp]
\centering\small
\setlength{\tabcolsep}{4pt}
\caption{GEOM-Drugs paired differences, X+Z minus X, with 95\% intervals. Agreement differences are percentage points; JS differences are in $10^{-3}$ nats.}
\label{tab:transition-geom-delta}
\begin{tabular}{ccrrrr}
\toprule
Grid & $t_0$ & Atom agreement $\Delta$ & Atom JS $\Delta$ & Bond agreement $\Delta$ & Bond JS $\Delta$ \\
\midrule
8 & 0.45 & \bootstat{+2.99}{+2.72}{+3.26} & \bootstat{-5.20}{-6.10}{-4.37} & \bootstat{-0.44}{-0.62}{-0.27} & \bootstat{+2.57}{+2.12}{+3.01} \\
8 & 0.65 & \bootstat{+2.99}{+2.73}{+3.26} & \bootstat{-4.53}{-5.36}{-3.72} & \bootstat{-0.95}{-1.10}{-0.81} & \bootstat{+2.45}{+2.07}{+2.82} \\
8 & 1.00 & \bootstat{+2.96}{+2.70}{+3.24} & \bootstat{-4.03}{-4.91}{-3.21} & \bootstat{-0.86}{-0.99}{-0.74} & \bootstat{+1.86}{+1.54}{+2.19} \\
\midrule
16 & 0.45 & \bootstat{+2.13}{+1.93}{+2.33} & \bootstat{-4.32}{-5.01}{-3.64} & \bootstat{-0.16}{-0.31}{-0.03} & \bootstat{+1.31}{+0.96}{+1.66} \\
16 & 0.65 & \bootstat{+2.16}{+1.97}{+2.35} & \bootstat{-4.42}{-5.13}{-3.74} & \bootstat{-0.56}{-0.68}{-0.45} & \bootstat{+1.18}{+0.87}{+1.48} \\
16 & 1.00 & \bootstat{+1.92}{+1.73}{+2.11} & \bootstat{-3.41}{-4.08}{-2.72} & \bootstat{-0.55}{-0.65}{-0.45} & \bootstat{+1.00}{+0.74}{+1.28} \\
\bottomrule
\end{tabular}
\end{table}

\clearpage
\subsection{Bond logit-sCT weight ablation on QM9}
\label{app:bond-logit-ablation}

We isolate the bond term by setting only its logit-sCT weight to zero. Standard bond supervision retains weight 0.5; atom and charge logit-sCT, coordinate sCT, and certainty regularization remain enabled.
The new run uses 300 training epochs, seed 12345, the final checkpoint, and normal sampling-time EMA.
Each budget generates 10,000 test molecules with the paper's generation protocol: Euler updates, generalized-arcsin $(2.85,0.563)$ times, temperature 0.9, the EDM categorical schedule, adaptive categorical noise, and no self-conditioning.
The coordinate noise standard deviation is 0.4 with factor 1.0.

\Cref{tab:bond-logit-ablation} shows that bond logit-sCT is useful for few-step generation: at 4 NFE it improves connected validity by 1.7 percentage points and molecule stability by 2.4 points; both metrics remain higher at 8 NFE.
At 16 and 100 NFE, the two variants differ by less than one percentage point on these two metrics. Removing bond logit-sCT lowers FCD at 4--16 NFE.
This experiment measures final generation quality; it does not remeasure the categorical-update stability diagnostic in \cref{app:transition-stability}.

\begin{table}[htbp]
\centering\small
\caption{QM9 bond logit-sCT ablation. Full-model values repeat \cref{tab:qm9-ablation-full} (three-training-run means); the zero-weight variant uses one training run. Rates are percentages. All settings retain standard bond supervision.}
\label{tab:bond-logit-ablation}
\resizebox{\linewidth}{!}{\begin{tabular}{clrrrrr}
\toprule
NFE & Model & Conn. validity $\uparrow$ & Mol. stability $\uparrow$ & FCD $\downarrow$ & Energy $\downarrow$ & Strain $\downarrow$ \\
\midrule
4 & TangentMol & 79.3 & 78.1 & 1.410 & 78.11 & 52.86 \\
4 & Without bond logit-sCT & 77.59 & 75.73 & 1.253 & 80.69 & 57.18 \\
8 & TangentMol & 93.3 & 94.1 & 0.990 & 38.09 & 17.67 \\
8 & Without bond logit-sCT & 92.34 & 93.85 & 0.969 & 36.81 & 17.43 \\
16 & TangentMol & 96.1 & 96.5 & 1.570 & 26.58 & 12.22 \\
16 & Without bond logit-sCT & 96.56 & 97.23 & 1.533 & 25.44 & 12.22 \\
100 & TangentMol & 98.8 & 98.2 & 2.300 & 23.78 & 9.61 \\
100 & Without bond logit-sCT & 99.03 & 99.05 & 2.338 & 22.08 & 8.59 \\
\bottomrule
\end{tabular}}
\end{table}

\clearpage
\subsection{Transfer to FlowMol3 on QM9}
\label{app:flowmol3-transfer}

FlowMol3~\citep{dunn2026flowmol3} differs from the VE instantiation in its DGL/GVP backbone, prior-to-data flow-matching path, masked categorical process, and CTMC sampler.
We train the QM9 models locally with the original FlowMol3 recipe and with an adjusted recipe, and compare the latter with and without TangentMol.
This separates the TangentMol loss contribution from changes in the training recipe.

\paragraph{Path and JVP adaptation.}
For the prior-to-data interpolant
\begin{equation}
    \vx_t=(1-t)\vx_{\rm prior}+t\vx_{\rm data},\qquad
    \mathbf{u}=\vx_{\rm data}-\vx_{\rm prior},
    \label{eq:fm-interpolant}
\end{equation}
we use noise level $\sigma=1-t$ and $s=\log\sigma$. The coordinate--time JVP direction is
\begin{equation}
    \left(\frac{\mathrm{d}\vx_t}{\mathrm{d}s},\frac{\mathrm{d}t}{\mathrm{d}s}\right)
    =\bigl(-(1-t)\mathbf{u},-(1-t)\bigr).
    \label{eq:fm-jvp-direction}
\end{equation}
Thus lower $s$ points toward the data endpoint, as in the VE formulation.
We construct targets for clean-coordinate predictions and categorical logits, hold categorical inputs fixed during the JVP, and restrict the categorical tangent and certainty losses to still-masked entries, matching FlowMol3's categorical training masks.
We retain the same masked RMS normalization form. This operator does not require a VE path; the direction and scale of its input tangent follow the chosen path and time coordinate.
The additive floor is not invariant to arbitrary rescaling: for $k>0$,
$k\tau/(k\operatorname{RMS}(\tau)+c)=\tau/(\operatorname{RMS}(\tau)+c/k)$.

\paragraph{Implementation.}
To support forward-mode AD through DGL message passing, we use equivalent pure-PyTorch operations inside the JVP context, leaving the network parameters and ordinary training/sampling forward unchanged.
The two forward implementations agree to $3\times10^{-5}$ in fp32; the JVP agrees with central finite differences to $10^{-9}$ relative error in fp64.
We use a 2,000-step tangent warm-up and coordinate weight $\lambda_x=1$, with categorical and certainty weights following the QM9 tangent/base ratios.
The tested coordinate weights 4 and 12 did not train successfully on this backbone; the reported results use 1. TangentMol loss weights received only limited tuning.

\begin{table}[htbp]
\centering\small
\caption{FlowMol3 QM9 training configurations. All models are trained from scratch. E1 and E2 share the adjusted recipe and differ only in the TangentMol objective.}
\label{tab:flowmol3-config}
\resizebox{\linewidth}{!}{\begin{tabular}{lccc}
\toprule
Setting & Original recipe & Adjusted baseline (E1) & TangentMol (E2) \\
\midrule
Training epochs & 500 & 100 & 100 \\
Updates for adjusted recipe & \dashcell & 75,300 & 75,300 \\
Initial learning rate & $2.5\times10^{-4}$ & $2.5\times10^{-4}$ & $2.5\times10^{-4}$ \\
Learning-rate warm-up & \dashcell & 1,000 steps & 1,000 steps \\
Learning-rate schedule & constant & cosine to 10\% & cosine to 10\% \\
Sampling EMA decay & 0 & 0.999 & 0.999 \\
Self-conditioning & enabled & disabled & disabled \\
TangentMol terms & none & none & coordinate, logit, certainty \\
Coordinate tangent weight & 0 & 0 & 1 \\
Tangent warm-up & \dashcell & \dashcell & 2,000 steps \\
\bottomrule
\end{tabular}}
\end{table}

\paragraph{Evaluation.}
Each setting uses one training seed and 10,000 generated molecules, evaluated using the paper's metric definitions and the QM9 test-set FCD reference of 12,903 molecules.
Sampling uses FlowMol3's CTMC sampler with a linear time grid and \texttt{hct}=0.9.
Sampler stochasticity $\eta$ is chosen by connected validity separately for each model and budget from the common grid $\{0,1,3,10,30\}$ for the low-NFE evaluation and $\{0,3,10,30\}$ for the high-NFE evaluation.
NFE includes the additional self-conditioning call for the original-recipe model.
The sampler is FlowMol3's own sampler; we do not substitute VEDA's generalized-arcsin/EDM sampling recipe.

\begin{table}[H]
\centering\small
\caption{FlowMol3 transfer on QM9 at low NFE. Connected validity and molecule stability are percentages. The original recipe is our reproduction; E1/E2 form the matched loss comparison. Strain here is the median.}
\label{tab:flowmol3-fewstep}
\resizebox{\linewidth}{!}{\begin{tabular}{clrrrrr}
\toprule
NFE & Model & Conn. validity $\uparrow$ & Mol. stability $\uparrow$ & FCD $\downarrow$ & Opt. RMSD $\downarrow$ & Strain median $\downarrow$ \\
\midrule
4 & Original recipe & 30.3 & 22.3 & 3.50 & 0.462 & 281.0 \\
4 & Adjusted baseline (E1) & 55.4 & 46.5 & 2.01 & 0.426 & 81.0 \\
4 & TangentMol (E2) & 62.9 & 56.9 & 1.48 & 0.406 & 39.0 \\
\midrule
8 & Original recipe & 71.4 & 65.7 & 1.63 & 0.361 & 25.2 \\
8 & Adjusted baseline (E1) & 82.8 & 78.6 & 1.38 & 0.364 & 18.5 \\
8 & TangentMol (E2) & 86.9 & 84.0 & 1.13 & 0.360 & 15.6 \\
\midrule
16 & Original recipe & 90.1 & 88.4 & 1.46 & 0.276 & 7.5 \\
16 & Adjusted baseline (E1) & 94.8 & 93.1 & 1.25 & 0.313 & 10.2 \\
16 & TangentMol (E2) & 96.4 & 95.4 & 1.09 & 0.324 & 12.0 \\
\bottomrule
\end{tabular}}
\end{table}

\paragraph{Few-step results.}
The original-recipe reproduction and E2 differ in both recipe and objective; only E1/E2 isolate the TangentMol loss.
The E2 results also exceed the FlowMol2 (FlowMol-CTMC) operating points in \cref{tab:main-results} on all three metrics at 4--16 NFE.
The mean energies for E1/E2 are 244.0/200.6, 75.2/66.0, and 48.7/44.0 at 4/8/16 NFE; mean strains are 225.4/179.8, 54.3/43.9, and 24.6/22.1.

\begin{table}[H]
\centering\small
\caption{FlowMol3 QM9 transfer at larger sampling budgets. Rates are percentages. Each row uses the $\eta$ selected by connected validity.}
\label{tab:flowmol3-highnfe}
\resizebox{\linewidth}{!}{\begin{tabular}{clrrrrrr}
\toprule
NFE & Model & $\eta$ & Conn. validity $\uparrow$ & Mol. stability $\uparrow$ & FCD $\downarrow$ & Opt. RMSD $\downarrow$ & Strain median $\downarrow$ \\
\midrule
30 & Original recipe & 10 & 98.3 & 98.0 & 1.33 & 0.241 & 5.6 \\
30 & Adjusted baseline (E1) & 10 & 98.7 & 98.1 & 1.12 & 0.290 & 8.0 \\
30 & TangentMol (E2) & 10 & 98.6 & 98.3 & 1.10 & 0.311 & 10.1 \\
\midrule
50 & Original recipe & 30 & 99.6 & 99.5 & 1.35 & 0.222 & 5.2 \\
50 & Adjusted baseline (E1) & 10 & 99.3 & 99.0 & 1.13 & 0.284 & 7.4 \\
50 & TangentMol (E2) & 10 & 99.3 & 99.1 & 1.16 & 0.309 & 9.6 \\
\midrule
100 & Original recipe & 30 & 99.9 & 99.9 & 1.33 & 0.205 & 5.1 \\
100 & Adjusted baseline (E1) & 30 & 99.8 & 99.7 & 1.20 & 0.266 & 6.7 \\
100 & TangentMol (E2) & 10 & 99.6 & 99.5 & 1.21 & 0.298 & 8.8 \\
\bottomrule
\end{tabular}}
\end{table}

\paragraph{Larger budgets.}
At 30--100 NFE, validity saturates and the matched models have similar connected validity and FCD, while E2 has higher optimized RMSD and median strain.
Thus the additional TangentMol gains are concentrated in the few-step regime.
At 100 NFE, E2 has lower FCD than the original-recipe model (1.21 versus 1.33), but the matched baseline already reaches 1.20.
These transfer results support few-step use on a non-VE backbone without establishing a general advantage at convergence.